\documentclass[11pt,twoside]{article}

\usepackage[utf8]{inputenc}
\usepackage{epsfig,amsfonts,color}
\usepackage{mathrsfs} 
\usepackage{amsmath, bbm, mathabx, amsthm}
\usepackage[font=small,skip=3pt]{caption} 
\usepackage[normalem]{ulem}
\usepackage[numbers,sort&compress]{natbib} 
\usepackage{amssymb, palatino, geometry,url}
\usepackage[colorlinks=true,linkcolor=blue,citecolor=blue,urlcolor=blue]{hyperref}
\usepackage{subcaption}
\usepackage{multirow}
\usepackage{algorithm}
\usepackage{algpseudocode}
\usepackage{tabularx}

\usepackage{graphicx} 

\usepackage{fancyhdr}
\numberwithin{equation}{section}

\newcommand{\amin}{\mathop{\mbox{argmin}}}

\usepackage{lineno}
\usepackage{float}
\usepackage[section]{placeins}

\usepackage[table]{xcolor}

\title{Simultaneous Estimation and Uncertainty Quantification for \\ Physics-Constrained Machine Learning\\ using Variational Inference}

\author{Angan Mukherjee and Victor M. Zavala\thanks{Corresponding Author: zavalatejeda@wisc.edu}\\[0.6em]
    {\small Department of Chemical \& Biological Engineering,}\\
    {\small \;University of Wisconsin-Madison, 1415 Engineering Drive, Madison, WI 53706, USA}
    }
\date{}

\begin{document}

\maketitle

\begin{abstract}
Physics-constrained machine learning (PCML) models embed physical knowledge into machine learning models to improve data efficiency, generalizability, and consistency. Quantifying the uncertainty of these models is critical for control, experimental design, and process design, but is challenging because such models embed neural networks (NNs) within complex physical structures. We propose a variational inference (VI) framework for PCML models (VI-PCML) that simultaneously estimates parameters and quantifies their uncertainty through a single optimization problem (a stochastic programming problem) that enforces the physics exactly for different parameter realizations. We also present a second-order method that solves a sequence of sample average approximations of the VI problem using a trust-region algorithm. We demonstrate the framework on a microkinetic model for CO oxidation, a continuous stirred-tank reactor, a membrane filtration process, and a vapor-liquid equilibrium model; here, the  NNs learn unknown kinetic, fouling, and thermodynamic relations. We show that the second-order method converges in all case studies and requires about 27 times less computing time than the first-order {\em Adam} method on the same sample sets. We also find that VI-PCML recovers the physical parameters in the presence of NN closures, whereas incorrect physics lead to biased and overconfident posteriors, and that quantifying the uncertainty of the NN components remains challenging.
\end{abstract}


\vfill
\clearpage

\section{Introduction} \label{sec:introduction}

Predictive models of chemical systems are increasingly built by fusing physical knowledge with data-driven components. Physics-constrained machine learning (PCML) is an umbrella term for modeling paradigms (often also referred to as hybrid modeling) that embed conservation laws, reaction kinetics, and thermodynamic relations into the structure or the training workflow of machine learning (ML) models \cite{mukherjee2026pcml, karniadakis2021piml, bradley2022perspectives}. The idea dates back to hybrid neural network-first principles models \cite{psichogios1992hybrid, thompson1994prior}, and has gained renewed attention with physics-informed neural networks (PINNs) \cite{raissi2019pinn}, hard-constrained neural networks \cite{mukherjee2024mass, mukherjee2024distributed, mukherjee2025thermo, chen2024hardlinear, lastrucci2025enforce}, and neural and universal differential equations \cite{chen2018node, rackauckas2020ude, lueg2025dae, thompson2026pcnode}. \emph{The main benefits of PCML are data efficiency, generalization outside the training domain, and physically consistent predictions} \cite{mukherjee2026pcml, sharma2022hybrid, rajulapati2022integration}.

PCML models are almost always trained with limited and noisy data \cite{karniadakis2021piml}, and their parameters and predictions are therefore uncertain. \emph{Uncertainty quantification (UQ) is critical for model deployment and verification, control, experimental design, and process design.} For instance, PCML models can be embedded in digital twins and control systems, which require uncertainty information to determine when predictions can be trusted, to make decisions that are robust to model errors, and to recommend informative experiments \cite{mukherjee2026pcml, thompson2023rnn}. UQ also provides a principled approach to compare model structures that embed different amounts of physics.

Despite its importance, PCML models are most often reported as point estimates, and UQ methods are still scarcely used in scientific machine learning \cite{psaros2023uq}. \emph{A key obstacle is that PCML models often have complex algebraic structures that embed neural networks (NNs) and physics}: NNs appear inside balances and constitutive relations, and predictions are defined implicitly through the solution of algebraic or differential equations. This complicates estimation and UQ in three ways. First, the parameters are heterogeneous: physical parameters with units, bounds, and physical meaning coexist with NN parameters that usually outnumber them. Second, the mapping from parameters to predictions is nonlinear and expensive to evaluate. Third, the NN and physical components can compensate for each other, which leads to correlated and partially identifiable parameters.

\emph{Existing estimation approaches address these challenges only partially.} Approaches based on point estimation, such as least squares or maximum likelihood estimation (MLE), do not quantify uncertainty \cite{bard1974, bates1988}. Bayesian approaches characterize the posterior density of the parameters \cite{gelman2013bda}, but exact inference requires an intractable integral over all parameters. Markov chain Monte Carlo (MCMC) \cite{metropolis1953, hastings1970, robert2004mcsm, hoffman2014nuts} is asymptotically exact but requires a large number of sequential model evaluations, each of which involves the integration of (often stiff) differential equations. The Laplace approximation \cite{tierney1986laplace, mackay1992practical, daxberger2021laplace} is inexpensive but local, and it relies on Hessians that might be singular, indefinite, or ill-scaled \cite{raue2009identifiability, gutenkunst2007sloppy}. Ensembles \cite{lakshminarayanan2017ensembles} and dropout \cite{gal2016dropout} are popular heuristics \cite{abdar2021uqreview}, but they do not target a well-defined posterior and do not reveal the uncertainty of physically meaningful parameters.

Variational inference (VI) casts Bayesian estimation as an optimization problem \cite{jordan1999variational, blei2017vi, zhang2019advances}: a tractable family of densities (e.g., Gaussian) is selected, and the member that is closest to the posterior, as measured by the Kullback-Leibler (KL) divergence, is identified. \emph{VI is unique in that it simultaneously conducts estimation and determines the samples of the parameters that are used to conduct UQ}: a single optimization problem (a stochastic programming problem) yields the best-fit parameters together with a density function from which parameter samples are readily drawn and propagated through the model. VI thereby overcomes some of the challenges of PCML models: it only requires evaluating and differentiating the model, regardless of its algebraic structure; it optimizes how close the approximation is to the posterior, rather than relying on the curvature at a single point; and its variational family can be tailored to heterogeneous parameters (e.g., distributions over the physical parameters and point estimates of the NN parameters). 

Section \ref{sec:vi_benefits} summarizes the benefits and limitations of VI relative to competing approaches. Combined with the reparameterization trick \cite{kingma2014vae, rezende2014stochastic} and automatic differentiation \cite{kucukelbir2017advi}, VI is solved with the stochastic gradient algorithms used to train ML models \cite{kingma2015adam, hoffman2013svi, ranganath2014bbvi}, and it is widely used in deep learning \cite{blundell2015weight}. \emph{Its application to PCML, however, remains largely underexplored.} Bayesian PINNs \cite{yang2021bpinn} provide UQ for soft-constrained PCML, and VI has recently been applied to universal differential equations \cite{schmid2025udeuq} and to physics-constrained neural ordinary differential equation (NODE) models \cite{thompson2026pcnode}. Open questions are how to formulate VI when the physics are enforced exactly, how to solve the resulting optimization problems efficiently, and how to use the resulting uncertainty characterizations to determine how much information is contained in the data and in the physics \cite{mukherjee2026pcml}.

VI is traditionally implemented using first-order methods (e.g., stochastic gradient descent and Adam), which can be slow to converge. These methods draw fresh Monte Carlo samples at every update; the resulting gradients are noisy, so that thousands of iterations are typically required and the methods often terminate at an iteration budget rather than at a verifiable stationary point. In the sample average approximation (SAA) \cite{kleywegt2002saa, shapiro2009lectures, kim2015saaguide}, a bank of samples is instead drawn once and frozen, which turns the VI objective into a deterministic nonlinear program that can be solved with second-order methods \cite{giordano2024dadvi, burroni2023saa}. Sequential SAA strategies, in which the bank is enlarged in stages with warm starts, reduce the number of model evaluations \cite{zimmermann2024visa, burroni2023saa}. To the best of our knowledge, \emph{the combination of sequential SAA with second-order trust-region methods \cite{conn2000trust, nocedal2006} has not been explored for PCML models}, in which every model evaluation requires solving a differential equation and its sensitivities. In this work, we present such a second-order method and compare it against first-order methods.

We consider four case studies. The first is microkinetic modeling (MKM) of heterogeneous catalysis \cite{motagamwala2021mkm, campbell2017drc}, in which the structure of the model is known and its kinetic parameters are uncertain; such uncertainties are known to propagate into large uncertainties in predicted rates \cite{matera2019progress, sutton2016correlated, medford2014reliability}. Here, we compare VI-PCML against purely data-driven models (NODEs), which can fit the data while violating physical principles such as the conservation of surface sites. In the other three case studies, the available physics are unknown, wrong, or partially wrong, and the missing relation is learned by an NN embedded within a first-principles model \cite{mukherjee2025hybridfpai, vonstosch2014hybrid, rackauckas2020ude}: a continuous stirred-tank reactor (CSTR) in which an NN learns the temperature dependence of a rate constant that departs from Arrhenius behavior \cite{bartholomew2001deactivation}; a membrane filtration process in which an NN learns the fouling behavior \cite{field1995critical, guo2012fouling}; and the vapor-liquid equilibrium (VLE) of a non-ideal mixture, a steady-state model in which an NN learns the excess Gibbs energy that ideal-solution models miss \cite{rittig2023gibbs}. In these models, the physical parameters (e.g., heats of reaction, heat-transfer coefficients, membrane permeances, or vapor pressures) matter for design and safety. This raises two questions: \emph{whether the physical parameters remain identifiable when a flexible ML component is present, and how their uncertainty can be quantified}.

This work is aimed at researchers and practitioners who are currently developing PCML models; \emph{our goal is to make UQ a routine part of PCML model development}. The {\em key contributions} are the following:
\begin{itemize}
\item We formulate VI for PCML models in which \emph{the physics are enforced exactly in the forward pass of every Monte Carlo sample, so that the resulting predictive distributions are physically consistent}.
\item We extend it to models with NN closures by \emph{placing the variational distribution over the (log-transformed) physical parameters and estimating the NN parameters jointly as point estimates}.
\item We present \emph{a second-order method for VI based on a sequential SAA with nested sample banks and warm starts}, solved with a trust-region method with Gauss-Newton curvature. Under a log-standard-deviation parameterization, the entropy term is linear in the variational parameters, so that the Gauss-Newton approximation neglects only the curvature of the residuals.
\item We compare first-order and second-order optimization of the same objective in terms of iterations and computing times, and we assess \emph{the consistency of the uncertainty estimates across optimizers, model formulations, and sample banks}.
\item We show that VI-PCML reveals which parameters are estimated reliably, quantifies the amount of information that is embedded in physical knowledge, recovers physical parameters in the presence of NN closures, and \emph{exposes incorrect closures through biased and overconfident posteriors}.
\end{itemize}

The paper is organized as follows. Section \ref{sec:method} reviews estimation approaches and develops the VI-PCML framework and its second-order implementation. Section \ref{sec:case_study} introduces the case studies, Section \ref{sec:results} presents the results (including computing times and the consistency of the uncertainty estimates), and Section \ref{sec:conclusions} closes the paper.

\section{Methodology} \label{sec:method}

\begin{figure}[htbp]
    \centering
    \includegraphics[width=0.9\textwidth]{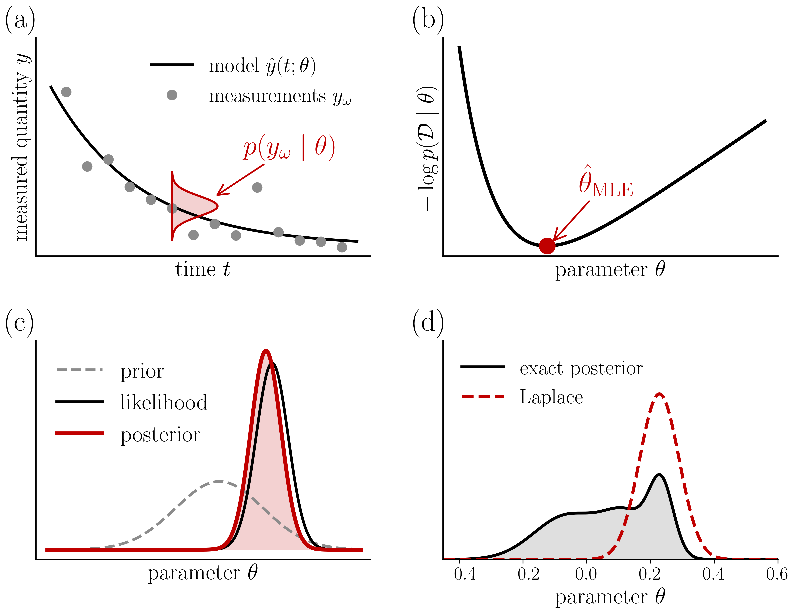}
    \caption{Parameter estimation approaches. (a) Measurement model: for a proposed $\theta$, the model is solved to obtain $\hat{y}(t;\theta)$, and the likelihood $p(y_\omega \mid \theta)$ measures its consistency with each measurement $y_\omega$. (b) MLE yields a point estimate $\hat{\theta}_{\mathrm{MLE}}$ without uncertainty or prior knowledge. (c) Bayesian estimation combines the prior and the likelihood into the posterior. (d) The Laplace approximation fits a Gaussian at the MAP estimate.}
    \label{fig:estimation}
\end{figure}

We begin by introducing a general PCML model and the estimation problem, and then progressively build from MLE and Bayesian estimation to the proposed VI-PCML framework. A schematic summary of the concepts discussed in Sections \ref{sec:mle}-\ref{sec:laplace} is presented in Figure \ref{fig:estimation}. Code and data to reproduce the results are available at: \url{https://github.com/zavalab/ML/tree/master/VI_PCML}.

\subsection{Problem Statement} \label{sec:setting}

\textit{Notation.} Bold lowercase symbols denote vectors and bold uppercase symbols denote matrices; a subscript $j$ on a non-bold symbol denotes the $j$-th element of the corresponding vector (e.g., $\theta_j$ is the $j$-th element of $\boldsymbol{\theta}$), and the superscript $\top$ denotes the transpose. The symbols ${\bf 0}$, ${\bf 1}$, and ${\bf I}$ denote the vector of zeros, the vector of ones, and the identity matrix; $\mathrm{diag}({\bf v})$ is the diagonal matrix with the vector ${\bf v}$ on its diagonal, and $\mathrm{blkdiag}(\cdot)$ is the block-diagonal matrix formed by its arguments. The symbol $\odot$ denotes the element-wise (Hadamard) product of two vectors of the same dimension, $({\bf a} \odot {\bf b})_j = a_j b_j$. The norm $\|\cdot\|$ is the Euclidean norm, and exponentials, logarithms, and powers of vectors are applied element-wise. The sets $\mathbb{R}_+$ and $\mathbb{Z}_+$ contain the positive real numbers and the positive integers. We use $p(\cdot)$ to denote probability densities and $p(\cdot \mid \cdot)$ to denote conditional densities (the number of parameters, which is also denoted as $p$, always appears without an argument), $\mathcal{N}({\bf m}, {\bf C})$ to denote the Gaussian density with mean ${\bf m}$ and covariance ${\bf C}$, $\mathcal{N}({\bf v} \mid {\bf m}, {\bf C})$ to denote its value at ${\bf v}$, and $\mathbb{E}_q[\cdot]$ to denote the expectation with respect to a density $q$. The operators $\nabla_{\boldsymbol{\theta}}$ and $\nabla^2_{\boldsymbol{\theta}}$ denote the gradient (or the Jacobian, for vector-valued functions) and the Hessian with respect to $\boldsymbol{\theta}$.

We consider a system whose outputs are measured in a set of observations $\Omega$; we denote the observation index as $\omega \in \Omega$ and the total number of observations as $|\Omega|$ (the cardinality of $\Omega$). A PCML model predicts the outputs of observation $\omega$ by solving a set of model equations:
\begin{equation}\label{eq:pcml}
{\bf F}\big({\bf x}_\omega, {\bf u}_\omega; \boldsymbol{\theta}\big) = {\bf 0}, \qquad \hat{\bf y}_\omega(\boldsymbol{\theta}) = {\bf h}({\bf x}_\omega) \in \mathbb{R}^{n_y}, \qquad \omega \in \Omega
\end{equation}
where ${\bf x}_\omega \in \mathbb{R}^{n_x}$ are the states (internal variables) of the model, ${\bf u}_\omega \in \mathbb{R}^{n_u}$ are the known conditions (inputs) of the observation, $\boldsymbol{\theta} \in \mathbb{R}^{p}$ is the vector of unknown parameters, ${\bf h}: \mathbb{R}^{n_x} \to \mathbb{R}^{n_y}$ is the output map, and $n_x, n_u, n_y, p \in \mathbb{Z}_+$ are the numbers of states, inputs, outputs, and parameters. The model equations ${\bf F}$ contain the physics (e.g., balances, constitutive relations, and constraints) and the embedded ML components; accordingly, the parameters $\boldsymbol{\theta} = (\boldsymbol{\theta}_P, \boldsymbol{\theta}_{ML})$ comprise physical parameters $\boldsymbol{\theta}_P$ (e.g., rate constants) and ML parameters $\boldsymbol{\theta}_{ML}$ (e.g., the weights and biases of a neural network (NN)) \cite{mukherjee2026pcml, rackauckas2020ude}. \emph{A purely mechanistic model ($\boldsymbol{\theta} = \boldsymbol{\theta}_P$) and a purely data-driven model ($\boldsymbol{\theta} = \boldsymbol{\theta}_{ML}$) are special cases.} The hat indicates that $\hat{\bf y}_\omega(\boldsymbol{\theta})$ is a model prediction, which changes with $\boldsymbol{\theta}$.

The abstract form \eqref{eq:pcml} covers explicit models (e.g., a hard-constrained NN that is evaluated directly), steady-state models (a system of algebraic equations that is solved at the conditions ${\bf u}_\omega$), and dynamic models. The estimation and UQ approaches discussed in this work only require the map from the parameters to the predictions, $\boldsymbol{\theta} \mapsto \hat{\bf y}_\omega(\boldsymbol{\theta})$, and its sensitivities; \emph{they do not rely on the model being dynamic}. Three of the four case studies of this work are dynamic models, which are the most demanding case because every evaluation of this map requires the numerical integration of differential equations; the fourth is a steady-state model (Section \ref{sec:case_vle}). Dynamic models have the form:
\begin{equation}\label{eq:pcml_dyn}
\dot{\bf x}(t) = {\bf f}\big({\bf x}(t); \boldsymbol{\theta}\big), \quad t \in [0,T], \qquad {\bf x}(0) = {\bf x}_0, \qquad \hat{\bf y}(t;\boldsymbol{\theta}) = {\bf h}\big({\bf x}(t;\boldsymbol{\theta})\big)
\end{equation}
where $t$ is time, $T \in \mathbb{R}_+$ is the final time, $\dot{\bf x}(t) = d{\bf x}(t)/dt$, ${\bf x}_0 \in \mathbb{R}^{n_x}$ is the known initial state, ${\bf f}$ is the vector field of the model (a NODE \cite{chen2018node} when it is purely data-driven), and ${\bf x}(t;\boldsymbol{\theta})$ is the solution at time $t$ for parameters $\boldsymbol{\theta}$. In this case, the predicted outputs $\hat{\bf y}(t;\boldsymbol{\theta})$ are functions of time, observation $\omega$ is collected at the time instant $t_\omega \in (0,T]$, and the corresponding prediction is the snapshot $\hat{\bf y}_\omega(\boldsymbol{\theta}) = \hat{\bf y}(t_\omega;\boldsymbol{\theta})$. The structure of ${\bf f}$ used in this work is discussed in Section \ref{sec:vipcml}.

The measurement ${\bf y}_\omega \in \mathbb{R}^{n_y}$ (without a hat) contains the $n_y$ outputs that are observed in the experiment for observation $\omega$ (for dynamic models, it is a snapshot of the outputs at the time instant $t_\omega$). \emph{The measurements are data: they are fixed and do not depend on the parameters.} The dataset is:
\begin{equation}\label{eq:data}
\mathcal{D} = \{(t_\omega, {\bf y}_\omega)\}_{\omega \in \Omega}
\end{equation}
(for models that are not dynamic, $t_\omega$ is replaced by the conditions ${\bf u}_\omega$). The difference between the measurement and its prediction, ${\bf y}_\omega - \hat{\bf y}_\omega(\boldsymbol{\theta})$, is the residual, and \emph{estimation seeks parameters that make the residuals small}. We assume an additive noise model:
\begin{equation}\label{eq:noise}
{\bf y}_\omega = \hat{\bf y}_\omega(\boldsymbol{\theta}) + \boldsymbol{\varepsilon}_\omega, \qquad \boldsymbol{\varepsilon}_\omega \sim \mathcal{N}({\bf 0}, \beta^2{\bf I}), \qquad \omega \in \Omega
\end{equation}
where $\boldsymbol{\varepsilon}_\omega \in \mathbb{R}^{n_y}$ is the measurement noise, which is assumed to be independent across observations, and $\beta \in \mathbb{R}_+$ is its standard deviation. \emph{Our goal is to estimate $\boldsymbol{\theta}$ together with its uncertainty, and to propagate this uncertainty into the model predictions.}

Parameter estimation approaches for data-driven and PCML models may be broadly categorized into: (a) point-estimation approaches, which identify a single best-fit parameter vector (e.g., least squares, MLE, and maximum a posteriori (MAP) estimation); (b) sampling-based Bayesian approaches, which generate samples from the posterior density (e.g., MCMC \cite{metropolis1953, hastings1970, hoffman2014nuts}); (c) resampling and ensemble approaches, which train multiple models from different initializations or data subsets (e.g., bootstrapping and deep ensembles \cite{lakshminarayanan2017ensembles}); and (d) deterministic approximations of the posterior, such as the Laplace approximation \cite{tierney1986laplace, mackay1992practical} and VI \cite{blei2017vi}. We discuss these approaches next, \emph{with an emphasis on the computational bottlenecks that motivate VI-PCML}.

\subsection{Likelihood and Maximum Likelihood Estimation} \label{sec:mle}

Under the noise model \eqref{eq:noise}, the likelihood of a single measurement for a given $\boldsymbol{\theta}$ is:
\begin{equation}\label{eq:lik_single}
p({\bf y}_\omega \mid \boldsymbol{\theta}) = \mathcal{N}\big({\bf y}_\omega \mid \hat{\bf y}_\omega(\boldsymbol{\theta}), \beta^2 {\bf I}\big)
\end{equation}
To evaluate the likelihood, \emph{we propose $\boldsymbol{\theta}$, solve the model \eqref{eq:pcml}, and evaluate how consistent its predictions are with the data} (Figure \ref{fig:estimation}a). For independent measurements, the likelihood of the dataset is:
\begin{equation}\label{eq:lik}
p(\mathcal{D} \mid \boldsymbol{\theta}) = \prod_{\omega \in \Omega} p({\bf y}_\omega \mid \boldsymbol{\theta})
\end{equation}
and the negative log likelihood is:
\begin{equation}\label{eq:nll}
-\log p(\mathcal{D} \mid \boldsymbol{\theta}) = \frac{1}{2\beta^2}\sum_{\omega \in \Omega} \big\|{\bf y}_\omega - \hat{\bf y}_\omega(\boldsymbol{\theta})\big\|^2 + \frac{|\Omega| n_y}{2}\log(2\pi\beta^2)
\end{equation}
MLE identifies the parameters that make the observed data most likely:
\begin{equation}\label{eq:mle}
\hat{\boldsymbol{\theta}}_{\mathrm{MLE}} \in \amin_{\boldsymbol{\theta}} \; -\log p(\mathcal{D} \mid \boldsymbol{\theta}) = \amin_{\boldsymbol{\theta}} \; \sum_{\omega \in \Omega} \big\|{\bf y}_\omega - \hat{\bf y}_\omega(\boldsymbol{\theta})\big\|^2
\end{equation}
where the second expression follows from dropping the terms and factors of \eqref{eq:nll} that do not depend on $\boldsymbol{\theta}$ (the noise standard deviation $\beta$ is assumed to be known). This is the familiar least squares problem (i.e., the data loss used to train ML models). A local solution must satisfy the score equations $\nabla_{\boldsymbol{\theta}} \log p(\mathcal{D}\mid\hat{\boldsymbol{\theta}}) = \beta^{-2}\sum_{\omega \in \Omega} {\bf J}_\omega(\hat{\boldsymbol{\theta}})^{\top}({\bf y}_\omega - \hat{\bf y}_\omega(\hat{\boldsymbol{\theta}})) = {\bf 0}$, where ${\bf J}_\omega(\boldsymbol{\theta}) = \nabla_{\boldsymbol{\theta}} \hat{\bf y}_\omega(\boldsymbol{\theta}) \in \mathbb{R}^{n_y \times p}$ is the sensitivity (Jacobian) of the predictions with respect to the parameters. For differential equation models, ${\bf J}_\omega$ is obtained by forward or adjoint sensitivity analysis, or by automatic differentiation (AD) through the numerical integrator \cite{biegler2010nlp}. The Hessian of the negative log likelihood at $\hat{\boldsymbol{\theta}}$ is approximated by its Gauss-Newton form $\beta^{-2}\sum_{\omega \in \Omega} {\bf J}_\omega^{\top}{\bf J}_\omega$ when residuals are small; this matrix is the Fisher information of the data, and its eigenvalues measure how well the parameters are defined by the data \cite{bates1988, raue2009identifiability}. \emph{MLE produces point estimates; it does not quantify parameter and predictive uncertainty, and it does not incorporate prior knowledge} (Figure \ref{fig:estimation}b). Moreover, when the Fisher information has zero or near-zero eigenvalues (as is common in kinetic models with correlated or \textit{sloppy} parameters \cite{gutenkunst2007sloppy}), the MLE problem is ill-posed and its solution depends on the initialization.

\subsection{Bayesian Estimation} \label{sec:bayes}

Bayesian estimation treats $\boldsymbol{\theta}$ as random and combines the data with the prior via Bayes' theorem \cite{gelman2013bda}:
\begin{equation}\label{eq:bayes}
p(\boldsymbol{\theta} \mid \mathcal{D}) = \frac{p(\mathcal{D} \mid \boldsymbol{\theta})\, p(\boldsymbol{\theta})}{p(\mathcal{D})}, \qquad p(\mathcal{D}) = \int p(\mathcal{D} \mid \boldsymbol{\theta})\, p(\boldsymbol{\theta})\, d\boldsymbol{\theta}
\end{equation}
Here, $p(\boldsymbol{\theta})$ is the prior (what we already knew about $\boldsymbol{\theta}$), $p(\mathcal{D} \mid \boldsymbol{\theta})$ is the likelihood (how well $\boldsymbol{\theta}$ explains the data), $p(\boldsymbol{\theta} \mid \mathcal{D})$ is the posterior (what we know about $\boldsymbol{\theta}$ after observing the data), and $p(\mathcal{D})$ is the marginal likelihood or evidence (Figure \ref{fig:estimation}c). We use a zero-mean isotropic Gaussian prior:
\begin{equation}\label{eq:prior}
p(\boldsymbol{\theta}) = \mathcal{N}({\bf 0}, \alpha^2 {\bf I}), \qquad -\log p(\boldsymbol{\theta}) = \frac{\|\boldsymbol{\theta}\|^2}{2\alpha^2} + \frac{p}{2}\log(2\pi\alpha^2)
\end{equation}
where $\alpha \in \mathbb{R}_+$ controls the strength of the prior. \emph{The posterior density characterizes the uncertainty of the parameters, and the uncertainty of the predictions is obtained by propagating it through the model}:
\begin{equation}\label{eq:predictive}
p(\hat{\bf y}(t) \mid \mathcal{D}) = \int p\big(\hat{\bf y}(t) \mid \boldsymbol{\theta}\big)\, p(\boldsymbol{\theta} \mid \mathcal{D})\, d\boldsymbol{\theta}
\end{equation}
Because the model is deterministic, $p(\hat{\bf y}(t) \mid \boldsymbol{\theta})$ is a point mass at $\hat{\bf y}(t;\boldsymbol{\theta})$; thus, \eqref{eq:predictive} is the distribution of the predicted outputs that is induced by the posterior of the parameters, and \emph{it is approximated in practice by solving the model for samples of the posterior}. The distribution of a new measurement ${\bf y}$ at time $t$ additionally includes the measurement noise, $p({\bf y} \mid \mathcal{D}) = \int \mathcal{N}\big({\bf y} \mid \hat{\bf y}(t;\boldsymbol{\theta}), \beta^2{\bf I}\big)\, p(\boldsymbol{\theta} \mid \mathcal{D})\, d\boldsymbol{\theta}$. The predictive bands reported in this work correspond to \eqref{eq:predictive} (i.e., they do not include the measurement noise), because we compare them against noise-free trajectories.

\emph{The computational bottleneck of Bayesian estimation is the evidence $p(\mathcal{D})$ in \eqref{eq:bayes}, which requires integrating over all parameters.} Exact posterior inference is therefore computationally intractable for large-scale, high-dimensional models. MCMC methods avoid computing $p(\mathcal{D})$ by constructing a Markov chain whose stationary distribution is the posterior \cite{metropolis1953, hastings1970, robert2004mcsm}, but they require a large number of sequential model evaluations (each involving the solution of \eqref{eq:pcml}), careful convergence diagnostics, and their cost grows rapidly with the number of parameters \cite{hoffman2014nuts, foremanmackey2013emcee}.

\subsection{Maximum a Posteriori Estimation and the Laplace Approximation} \label{sec:laplace}

A computational shortcut is to identify the mode of the posterior, which yields the MAP estimate:
\begin{equation}\label{eq:map}
\hat{\boldsymbol{\theta}}_{\mathrm{MAP}} \in \amin_{\boldsymbol{\theta}} \; \Psi(\boldsymbol{\theta}), \qquad \Psi(\boldsymbol{\theta}) = \frac{1}{2\beta^2}\sum_{\omega \in \Omega} \big\|{\bf y}_\omega - \hat{\bf y}_\omega(\boldsymbol{\theta})\big\|^2 + \frac{\|\boldsymbol{\theta}\|^2}{2\alpha^2}
\end{equation}
Note that $p(\mathcal{D})$ does not depend on $\boldsymbol{\theta}$ and is not needed to solve \eqref{eq:map}. The MAP problem is the least squares problem \eqref{eq:mle} with a ridge (Tikhonov) regularization term; in other words, \emph{the prior acts as a regularizer that makes the estimation problem better posed}. The Laplace approximation \cite{tierney1986laplace, mackay1992practical} approximates the posterior by a Gaussian centered at the MAP estimate:
\begin{equation}\label{eq:laplace}
p(\boldsymbol{\theta} \mid \mathcal{D}) \approx \mathcal{N}\big(\hat{\boldsymbol{\theta}}_{\mathrm{MAP}}, {\bf H}^{-1}\big), \qquad {\bf H} = \nabla^2_{\boldsymbol{\theta}}\Psi(\hat{\boldsymbol{\theta}}_{\mathrm{MAP}}) \approx \frac{1}{\beta^2}\sum_{\omega \in \Omega}{\bf J}_\omega^{\top}{\bf J}_\omega + \frac{1}{\alpha^2}{\bf I}
\end{equation}
where the last expression is the Gauss-Newton approximation, which makes the contributions of the data (Fisher information) and of the prior explicit. 

To see where this approximation comes from, and why it works well when the nonlinearity of the model is mild, note that the posterior can be written as $p(\boldsymbol{\theta} \mid \mathcal{D}) \propto \exp(-\Psi(\boldsymbol{\theta}))$, and consider the Taylor expansion of $\Psi$ around the MAP estimate:
\begin{equation}\label{eq:taylor}
\Psi(\boldsymbol{\theta}) = \Psi(\hat{\boldsymbol{\theta}}_{\mathrm{MAP}}) + \frac{1}{2}\big(\boldsymbol{\theta} - \hat{\boldsymbol{\theta}}_{\mathrm{MAP}}\big)^{\top}{\bf H}\,\big(\boldsymbol{\theta} - \hat{\boldsymbol{\theta}}_{\mathrm{MAP}}\big) + \mathcal{R}(\boldsymbol{\theta})
\end{equation}
where the first-order term is absent because the gradient of $\Psi$ vanishes at the MAP estimate, and $\mathcal{R}(\boldsymbol{\theta})$ is a remainder that collects the terms of third and higher order. If the remainder is neglected, $\exp(-\Psi(\boldsymbol{\theta}))$ is proportional to the exponential of a quadratic function of $\boldsymbol{\theta}$, which is a Gaussian density with mean $\hat{\boldsymbol{\theta}}_{\mathrm{MAP}}$ and covariance ${\bf H}^{-1}$; this is the Laplace approximation \eqref{eq:laplace}. \emph{The quality of the approximation is therefore determined by the size of the remainder $\mathcal{R}$, and the remainder is determined by the nonlinearity of the model.} To see this, linearize the predictions around the MAP estimate:
\begin{equation}\label{eq:linearization}
\hat{\bf y}_\omega(\boldsymbol{\theta}) \approx \hat{\bf y}_\omega(\hat{\boldsymbol{\theta}}_{\mathrm{MAP}}) + {\bf J}_\omega(\hat{\boldsymbol{\theta}}_{\mathrm{MAP}})\,\big(\boldsymbol{\theta} - \hat{\boldsymbol{\theta}}_{\mathrm{MAP}}\big), \qquad \omega \in \Omega
\end{equation}
If the model is linear in the parameters, \eqref{eq:linearization} holds with equality for all $\boldsymbol{\theta}$. The residuals are then linear in $\boldsymbol{\theta}$, the objective $\Psi$ (a sum of squared residuals plus a quadratic prior term) is exactly quadratic, the remainder $\mathcal{R}$ is zero, and the Gauss-Newton expression for ${\bf H}$ in \eqref{eq:laplace} is exact. In this case, \emph{the posterior is exactly Gaussian and the Laplace approximation involves no error}.

If the model is nonlinear, the remainder $\mathcal{R}$ contains the second and higher derivatives of the predictions with respect to the parameters (i.e., the curvature of the model), and the Laplace approximation is accurate only if $\mathcal{R}$ is small over the region in which the posterior has significant mass, which extends a few posterior standard deviations around the MAP estimate. In other words, what matters is not whether the model is nonlinear, but whether it is nonlinear \textit{over the range of parameters that the data cannot rule out}: the approximation works well when the error of the linearization \eqref{eq:linearization} over this range is small compared with the measurement noise $\beta$. This explains two regimes in which the Laplace approximation is reliable. The first is when the nonlinearity of the model is mild, so that the linearization is accurate even over a wide range of parameters. The second is when the data are informative (many measurements and low noise), so that the posterior is narrow and concentrates in a small neighborhood of the MAP estimate, within which any smooth model is nearly linear; this is the regime in which posteriors are known to become Gaussian as the amount of data increases \cite{gelman2013bda}. Conversely, the approximation deteriorates when the data are scarce or noisy and the model is strongly nonlinear, because the posterior then spreads over a region in which the curvature of the model is significant, and it becomes skewed, curved, or multimodal. This is often the case for PCML models, which are trained with limited data, whose predictions depend on the parameters through the solution of differential equations, and whose parameters can vary over orders of magnitude.

The Laplace approximation has additional limitations for PCML models (Figure \ref{fig:estimation}d). First, it is a local approximation constructed from the curvature at a single point; it does not measure how far it is from the true posterior, and cannot capture skewed, heavy-tailed, or multimodal posteriors. Second, Hessians of PCML models can be singular or nearly singular (e.g., when parameters are non-identifiable and the prior is weak) or indefinite (e.g., when the optimizer stops at a point that is not a local minimum), ill-scaled (e.g., when rate constants span several orders of magnitude), and computationally expensive to evaluate and invert for models with many parameters (the storage cost of ${\bf H}$ scales as $\mathcal{O}(p^2)$ and its factorization as $\mathcal{O}(p^3)$) \cite{daxberger2021laplace}. Regularizing the Hessian (e.g., by eigenvalue clipping) to obtain a valid covariance alters the very uncertainty characterization that one seeks to compute. These limitations motivate the following question: \textit{can we obtain a distribution and directly optimize how close it is to the true posterior?}

\subsection{Variational Inference} \label{sec:vi}

The approaches discussed so far leave a gap. MLE and MAP estimation are optimization problems that can be solved efficiently, but they deliver a single point and no uncertainty. Exact Bayesian estimation delivers the full posterior, but it requires the evidence, which is intractable, or long sampling procedures such as MCMC. The Laplace approximation sits in between: it is inexpensive, but it is constructed from the curvature of the posterior at a single point, and it is reliable only when the model is nearly linear over the range of plausible parameters (Section \ref{sec:laplace}). \emph{What is missing is an approach that retains the computational convenience of optimization, delivers a distribution rather than a point, and does not rely on local information alone.}

\begin{figure}[htbp]
    \centering
    \includegraphics[width=0.99\textwidth]{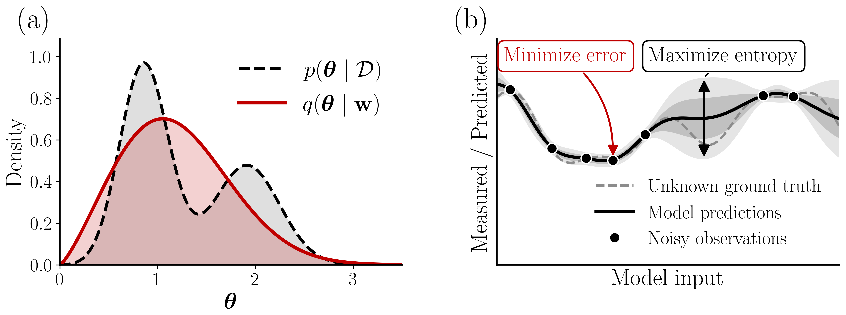}
    \caption{Variational inference. (a) VI approximates the posterior $p(\boldsymbol{\theta} \mid \mathcal{D})$ with a simple density $q(\boldsymbol{\theta} \mid {\bf w})$ by minimizing the KL divergence between them. (b) The reverse KL objective balances three terms: the error between the model and the data, the deviation from the prior, and the entropy of the approximation.}
    \label{fig:vi_concept}
\end{figure}

VI fills this gap \cite{jordan1999variational, blei2017vi}. The idea is to turn the question posed at the end of Section \ref{sec:laplace} into an optimization problem: instead of computing the posterior, we postulate a family of simple densities that are easy to evaluate and to sample from, and \emph{we search within this family for the member that is closest to the posterior}. The decision variables of this optimization problem are no longer the model parameters $\boldsymbol{\theta}$ themselves, but the (hyper)parameters that define the shape of the approximating density (e.g., its means and standard deviations). To formalize this idea, let $q(\boldsymbol{\theta} \mid {\bf w})$ denote a member of a tractable family of densities, parameterized by the variational parameters ${\bf w} \in \mathbb{R}^{n_w}$, where $n_w \in \mathbb{Z}_+$ is the number of variational parameters. VI identifies the variational parameters that minimize the KL divergence between $q$ and the posterior:
\begin{equation}\label{eq:vi_problem}
{\bf w}^* \in \amin_{{\bf w}} \; \mathrm{KL}\big[q(\boldsymbol{\theta} \mid {\bf w}) \,\|\, p(\boldsymbol{\theta} \mid \mathcal{D})\big], \qquad \mathrm{KL}\big[q \,\|\, p\big] = \mathbb{E}_{q}\left[\log \frac{q(\boldsymbol{\theta} \mid {\bf w})}{p(\boldsymbol{\theta} \mid \mathcal{D})}\right]
\end{equation}
The KL divergence is non-negative and is zero if and only if the two densities coincide; \emph{it directly measures how close the approximation is to the posterior} (Figure \ref{fig:vi_concept}a). The divergence in \eqref{eq:vi_problem} is the reverse KL divergence, because the expectation is taken with respect to the approximation $q$ rather than with respect to the posterior \cite{blei2017vi, zimmermann2024visa}. Substituting Bayes' theorem \eqref{eq:bayes} into \eqref{eq:vi_problem}, we obtain:
\begin{align}\label{eq:kl_expand}
\mathrm{KL}\big[q(\boldsymbol{\theta} \mid {\bf w}) \,\|\, p(\boldsymbol{\theta} \mid \mathcal{D})\big]
&= \mathbb{E}_{q}\big[\log q(\boldsymbol{\theta} \mid {\bf w})\big] - \mathbb{E}_{q}\big[\log p(\mathcal{D} \mid \boldsymbol{\theta})\big] - \mathbb{E}_{q}\big[\log p(\boldsymbol{\theta})\big] + \log p(\mathcal{D})
\end{align}
The evidence $\log p(\mathcal{D})$ does not depend on ${\bf w}$; thus, \emph{the intractable integral in \eqref{eq:bayes} never needs to be computed}, and minimizing the KL divergence is equivalent to minimizing the objective:
\begin{equation}\label{eq:kl_obj}
\mathcal{L}({\bf w}) = \underbrace{\mathbb{E}_{q}\big[-\log p(\mathcal{D} \mid \boldsymbol{\theta})\big]}_{\text{data misfit}} + \underbrace{\mathbb{E}_{q}\big[-\log p(\boldsymbol{\theta})\big]}_{\text{deviation from prior}} - \underbrace{\mathbb{E}_{q}\big[-\log q(\boldsymbol{\theta} \mid {\bf w})\big]}_{\text{entropy } \mathbb{H}[q]}
\end{equation}
The negative of $\mathcal{L}({\bf w})$ is the evidence lower bound (ELBO), because $\log p(\mathcal{D}) = -\mathcal{L}({\bf w}) + \mathrm{KL}[q\,\|\,p] \ge -\mathcal{L}({\bf w})$ \cite{blei2017vi}. The objective \eqref{eq:kl_obj} reveals that VI balances three conflicting objectives (Figure \ref{fig:vi_concept}b): (i) minimizing the expected error between the model and the data, which pulls $q$ towards parameters that explain the data; (ii) minimizing the expected deviation from the prior, which acts as a regularizer; and (iii) maximizing the entropy of $q$, which prevents $q$ from collapsing to a point estimate and spreads the probability mass over all parameters that are consistent with the data and the prior. \emph{It is this third term that distinguishes VI from MAP estimation and that enables UQ.}

\subsubsection{Benefits of VI over Competing Approaches} \label{sec:vi_benefits}

Table \ref{tab:approaches} compares VI with the approaches discussed in Sections \ref{sec:mle}-\ref{sec:laplace}. The benefits of VI for PCML models can be summarized as follows:
\begin{itemize}
\item \textit{Estimation and UQ are obtained simultaneously.} A single optimization problem delivers the parameter estimates (the means of $q$) and their uncertainty (the spread of $q$). In contrast, MLE and MAP estimation provide no uncertainty, the Laplace approximation requires a Hessian after estimation, and ensembles require solving the estimation problem many times.
\item \textit{UQ is an optimization problem and not a sampling procedure.} VI can therefore use the algorithms, software, and convergence criteria of nonlinear programming, including the second-order methods of Section \ref{sec:saa}, and its solution can be warm-started when new data are collected. MCMC, in contrast, relies on long sequential chains whose convergence is difficult to diagnose.
\item \textit{Model evaluations are independent.} For fixed variational parameters, the Monte Carlo samples of $q$ are propagated through the model independently of each other and can be evaluated in parallel, whereas the model evaluations of an MCMC chain are sequential.
\item \textit{The approximation is optimized over the parameter space and not at a single point.} The objective \eqref{eq:kl_obj} averages the fit of the model over all parameters that are plausible under $q$, and its value (the negative ELBO) is a quantitative measure that can be used to compare variational families and model structures. The Laplace approximation, in contrast, is constructed from the curvature at the MAP estimate, fails when the Hessian is singular or indefinite, and does not measure how far it is from the posterior.
\item \textit{Only model evaluations and first derivatives are required.} VI does not require the model to have a particular algebraic structure; the model only needs to be solved and differentiated for a parameter sample. The physics can be enforced exactly for every sample (Section \ref{sec:vipcml}).
\item \textit{The variational family can be tailored to the parameters.} Different types of distributions can be assigned to different parameters, such as log-normal distributions for positive physical parameters and point estimates for NN parameters (Section \ref{sec:vi_hybrid}). The uncertainty is thereby attached to physically meaningful parameters, which is not the case for ensembles and dropout.
\end{itemize}
These benefits come at a price: \emph{VI is an approximation whose quality is limited by the variational family}. In particular, the reverse KL divergence favors approximations that concentrate on a single mode of the posterior, and mean-field families neglect the correlations among parameters and tend to underestimate posterior variances \cite{blei2017vi, giordano2024dadvi}. MCMC therefore remains the reference when it is affordable, and richer variational families can be used when correlations are important.

\subsubsection{Gaussian Likelihood, Prior, and Variational Family} \label{sec:vi_gauss}

The objective \eqref{eq:kl_obj} simplifies considerably for a common case in which the likelihood, the prior, and the variational family are Gaussian. We use a mean-field (diagonal) Gaussian family:
\begin{equation}\label{eq:qfamily}
q(\boldsymbol{\theta} \mid {\bf w}) = \mathcal{N}\big(\boldsymbol{\mu}, \mathrm{diag}(\boldsymbol{\sigma}^2)\big), \qquad \boldsymbol{\sigma} = e^{{\bf s}}, \qquad {\bf w} = (\boldsymbol{\mu}, {\bf s}) \in \mathbb{R}^{2p}
\end{equation}
where $\boldsymbol{\mu} \in \mathbb{R}^p$ is the vector of means, $\boldsymbol{\sigma} \in \mathbb{R}^p_+$ is the vector of standard deviations, ${\bf s} \in \mathbb{R}^p$ is the vector of log standard deviations, and the exponential and the square are applied element-wise; the number of variational parameters is thus $n_w = 2p$. \emph{The log parameterization ensures that $\sigma_j > 0$ without imposing explicit bounds.} For this family, the entropy is available in closed form:
\begin{equation}\label{eq:entropy}
\mathbb{H}[q] = \sum_{j=1}^{p} s_j + \frac{p}{2}\big(1 + \log 2\pi\big)
\end{equation}

\begin{table}[htbp]
\centering
\caption{Comparison of parameter estimation and UQ approaches for PCML models. Here, $p$ is the number of parameters, $K$ is the number of Monte Carlo samples, and $M$ is the number of ensemble members; a model solve refers to the solution of \eqref{eq:pcml} together with its sensitivities.}
\label{tab:approaches}
\small
\setlength{\tabcolsep}{4pt}
\renewcommand{\arraystretch}{1.3}
\begin{tabularx}{\textwidth}{@{}
>{\raggedright\arraybackslash}p{2.4cm}
>{\raggedright\arraybackslash}X
>{\raggedright\arraybackslash}X
>{\raggedright\arraybackslash}X
@{}}
\hline
\textbf{Approach} & \textbf{Uncertainty characterization} & \textbf{Computational work} & \textbf{Main limitations} \\
\hline
MLE and MAP & None (point estimate) & One optimization problem & No UQ; can be ill-posed \\
Laplace & Gaussian centered at the MAP estimate & One optimization problem and one $p \times p$ Hessian & Local; Hessian can be singular or ill-scaled \\
MCMC & Samples of the posterior (asymptotically exact) & Long sequential chains of model solves & Expensive; convergence is hard to diagnose \\
Ensembles & Spread of $M$ point estimates & $M$ optimization problems & No well-defined posterior \\
VI (this work) & Closest density to the posterior within a family & One optimization problem with $K$ parallel model solves & Limited by the family; mean-field neglects correlations \\
\hline
\end{tabularx}
\end{table}

The remaining expectations in \eqref{eq:kl_obj} involve the model predictions $\hat{\bf y}_\omega(\boldsymbol{\theta})$, which are nonlinear functions of $\boldsymbol{\theta}$ defined implicitly through the solution of \eqref{eq:pcml}, and therefore cannot be computed in closed form. To estimate them, we use the reparameterization trick \cite{kingma2014vae, rezende2014stochastic}, which \emph{expresses a sample from $q$ as a differentiable transformation of a parameter-free random variable}:
\begin{equation}\label{eq:reparam}
\boldsymbol{\theta} = T_{{\bf w}}(\boldsymbol{\epsilon}) = \boldsymbol{\mu} + e^{{\bf s}} \odot \boldsymbol{\epsilon}, \qquad \boldsymbol{\epsilon} \sim \mathcal{N}({\bf 0}, {\bf I})
\end{equation}
where $T_{{\bf w}}$ is the transformation that maps a standard normal sample $\boldsymbol{\epsilon} \in \mathbb{R}^{p}$ (not to be confused with the measurement noise $\boldsymbol{\varepsilon}_\omega$) to a parameter sample, and $\odot$ denotes the element-wise (Hadamard) product of two vectors of the same dimension, $({\bf a} \odot {\bf b})_j = a_j b_j$. In other words, \eqref{eq:reparam} reads $\theta_j = \mu_j + e^{s_j}\epsilon_j = \mu_j + \sigma_j \epsilon_j$ for $j = 1,\dots,p$: \emph{each parameter sample is obtained by scaling a standard normal sample with the standard deviation and shifting it by the mean}. This product should not be confused with the Kronecker product, which is denoted as $\otimes$ and is not used in this work. Because the density of $\boldsymbol{\epsilon}$ does not depend on ${\bf w}$, expectations with respect to $q$ can be rewritten as expectations with respect to $\boldsymbol{\epsilon}$, and the gradient can be moved inside the expectation \cite{kucukelbir2017advi}. Substituting \eqref{eq:nll}, \eqref{eq:prior}, \eqref{eq:entropy}, and \eqref{eq:reparam} into \eqref{eq:kl_obj} and dropping constants that do not depend on ${\bf w}$, we obtain:
\begin{equation}\label{eq:L_exact}
\mathcal{L}({\bf w}) = \mathbb{E}_{\boldsymbol{\epsilon} \sim \mathcal{N}({\bf 0},{\bf I})}\left[\Psi\big(T_{{\bf w}}(\boldsymbol{\epsilon})\big)\right] - \sum_{j=1}^{p} s_j 
\end{equation}
where $\Psi$ is exactly the MAP objective \eqref{eq:map} and, with a slight abuse of notation, we keep the symbol $\mathcal{L}$ for the objective without its constant terms (which do not affect the minimizer). In other words, \emph{VI minimizes the expected MAP objective under $q$, regularized by the entropy of $q$}. The expectation is estimated by Monte Carlo averaging over $K \in \mathbb{Z}_+$ independent samples $\{\boldsymbol{\epsilon}^{(k)}\}_{k=1}^{K}$ of the standard normal distribution (the superscript $(k)$ denotes the $k$-th sample), which yields:
\begin{equation}\label{eq:LK}
\mathcal{L}_K(\boldsymbol{\mu}, {\bf s}) = \frac{1}{K}\sum_{k=1}^{K}\left[\sum_{\omega \in \Omega}\frac{\big\|{\bf y}_\omega - \hat{\bf y}_\omega\big(\boldsymbol{\mu} + e^{{\bf s}} \odot \boldsymbol{\epsilon}^{(k)}\big)\big\|^2}{2\beta^2} + \frac{\big\|\boldsymbol{\mu} + e^{{\bf s}} \odot \boldsymbol{\epsilon}^{(k)}\big\|^2}{2\alpha^2}\right] - \sum_{j=1}^{p} s_j
\end{equation}
\emph{The three terms in \eqref{eq:LK} correspond to the data misfit, the deviation from the prior, and the entropy, respectively.} We note that the prior expectation is also available in closed form, $\mathbb{E}_q[\|\boldsymbol{\theta}\|^2] = \sum_j (\mu_j^2 + \sigma_j^2)$; in this work, we estimate it with the same Monte Carlo samples, which is unbiased and keeps all terms of the objective on a common sample basis. Applying the chain rule to \eqref{eq:LK}, the gradients are:
\begin{subequations}\label{eq:grad}
\begin{align}
\nabla_{\boldsymbol{\mu}} \mathcal{L}_K &= \frac{1}{K}\sum_{k=1}^{K} \nabla_{\boldsymbol{\theta}}\Psi\big(\boldsymbol{\theta}^{(k)}\big) \\
\nabla_{{\bf s}} \mathcal{L}_K &= \frac{1}{K}\sum_{k=1}^{K} \nabla_{\boldsymbol{\theta}}\Psi\big(\boldsymbol{\theta}^{(k)}\big) \odot e^{{\bf s}} \odot \boldsymbol{\epsilon}^{(k)} - {\bf 1}
\end{align}
\end{subequations}
where $\boldsymbol{\theta}^{(k)} = T_{{\bf w}}(\boldsymbol{\epsilon}^{(k)})$ is the $k$-th parameter sample, ${\bf 1}$ arises from the entropy term, and $\nabla_{\boldsymbol{\theta}}\Psi(\boldsymbol{\theta}) = -\beta^{-2}\sum_{\omega \in \Omega} {\bf J}_\omega(\boldsymbol{\theta})^{\top}({\bf y}_\omega - \hat{\bf y}_\omega(\boldsymbol{\theta})) + \alpha^{-2}\boldsymbol{\theta}$. In practice, all derivatives are computed by AD through the differential equation solver \cite{jax2018github}. An important feature of \eqref{eq:LK}-\eqref{eq:grad} is that \emph{the contributions of the $K$ samples are independent}: for a fixed ${\bf w}$, each sample requires one forward solution of \eqref{eq:pcml} and its sensitivities, and the samples can be evaluated in parallel and combined through a final reduction.

\subsubsection{Stochastic First-Order Optimization} \label{sec:sgd}

Because $\mathcal{L}_K$ is an unbiased estimator of $\mathcal{L}$ for any $K$, \emph{the standard approach to VI is stochastic gradient descent}: at every update, fresh samples $\boldsymbol{\epsilon}^{(k)}$ are drawn, the gradient \eqref{eq:grad} is evaluated, and the variational parameters are updated using a first-order method such as Adam \cite{kingma2015adam, hoffman2013svi, ranganath2014bbvi}. We refer to this approach as Adam-SGD. Algorithm \ref{alg:adam_sgd} summarizes our implementation. Each update uses a single observation $\omega$ (selected by random reshuffling within each epoch) and $K$ fresh samples, and it is based on the contribution of that observation to the objective:
\begin{equation}\label{eq:LK_obs}
\mathcal{L}_K^{\omega}({\bf w}) = \frac{1}{K}\sum_{k=1}^{K}\left[\frac{\big\|{\bf y}_\omega - \hat{\bf y}_\omega\big(\boldsymbol{\theta}^{(k)}\big)\big\|^2}{2\beta^2} + \frac{1}{|\Omega|}\frac{\big\|\boldsymbol{\theta}^{(k)}\big\|^2}{2\alpha^2}\right] - \frac{1}{|\Omega|}\sum_{j=1}^{p} s_j, \qquad \boldsymbol{\theta}^{(k)} = \boldsymbol{\mu} + e^{{\bf s}} \odot \boldsymbol{\epsilon}^{(k)}
\end{equation}
The prior and entropy terms are scaled by $1/|\Omega|$, so that summing the contributions \eqref{eq:LK_obs} over all the observations of an epoch recovers \eqref{eq:LK}. The gradient is clipped element-wise and then rescaled to a maximum norm before each Adam step, which improves robustness against occasional stiff or unstable parameter samples. In Algorithm \ref{alg:adam_sgd}, $\eta$ is the learning rate, $\zeta_1$ and $\zeta_2$ are the decay rates of the running averages $\boldsymbol{\nu}_1$ and $\boldsymbol{\nu}_2$ of the gradient and of its element-wise square, $\xi$ is a small constant that prevents division by zero, and the square root and the division in the update are applied element-wise; we use $\zeta_1 = 0.9$, $\zeta_2 = 0.999$, $\xi = 10^{-8}$, $c_{\mathrm{clip}} = 10^{3}$, and $g_{\max} = 1$. Note that \emph{the algorithm returns the estimates of the parameters (the means $\boldsymbol{\mu}$) and their uncertainty (the standard deviations $e^{{\bf s}}$) simultaneously}, and that the physics are enforced in the forward pass of every sample (line 7).

\begin{algorithm}[htbp]
\caption{VI with a stochastic first-order method (Adam-SGD)}
\label{alg:adam_sgd}
\begin{algorithmic}[1]
\Require dataset $\mathcal{D} = \{(t_\omega, {\bf y}_\omega)\}_{\omega \in \Omega}$; standard deviations $\alpha$ (prior) and $\beta$ (noise); initial guess ${\bf w} = (\boldsymbol{\mu}, {\bf s})$; samples $K$; epochs $n_{\mathrm{ep}}$; learning rate $\eta$; decay rates $\zeta_1$, $\zeta_2$; constant $\xi$; thresholds $c_{\mathrm{clip}}$, $g_{\max}$
\State $\boldsymbol{\nu}_1 \gets {\bf 0}$, $\boldsymbol{\nu}_2 \gets {\bf 0}$, $n \gets 0$
\For{epoch $= 1, \dots, n_{\mathrm{ep}}$}
    \State Shuffle the order of the observations in $\Omega$
    \For{each observation $\omega \in \Omega$}
        \State Draw fresh samples $\boldsymbol{\epsilon}^{(k)} \sim \mathcal{N}({\bf 0}, {\bf I})$, $k = 1, \dots, K$
        \State Compute the parameter samples $\boldsymbol{\theta}^{(k)} \gets \boldsymbol{\mu} + e^{{\bf s}} \odot \boldsymbol{\epsilon}^{(k)}$, $k = 1, \dots, K$ \Comment{reparameterization}
        \State Solve the PCML model \eqref{eq:pcml} for each $\boldsymbol{\theta}^{(k)}$ to obtain $\hat{\bf y}_\omega(\boldsymbol{\theta}^{(k)})$ \Comment{forward pass}
        \State Compute the gradient ${\bf g} \gets \nabla_{{\bf w}} \mathcal{L}_K^{\omega}({\bf w})$ of \eqref{eq:LK_obs} by AD \Comment{backward pass}
        \State Clip the elements of ${\bf g}$ to $[-c_{\mathrm{clip}}, c_{\mathrm{clip}}]$, and set ${\bf g} \gets {\bf g} \cdot \min\{1, g_{\max}/\|{\bf g}\|\}$
        \State $n \gets n + 1$
        \State $\boldsymbol{\nu}_1 \gets \zeta_1 \boldsymbol{\nu}_1 + (1 - \zeta_1)\,{\bf g}$, \quad $\boldsymbol{\nu}_2 \gets \zeta_2 \boldsymbol{\nu}_2 + (1 - \zeta_2)\,{\bf g} \odot {\bf g}$
        \State ${\bf w} \gets {\bf w} - \eta\, \dfrac{\boldsymbol{\nu}_1/(1 - \zeta_1^{\,n})}{\sqrt{\boldsymbol{\nu}_2/(1 - \zeta_2^{\,n})} + \xi}$ \Comment{Adam update of $\boldsymbol{\mu}$ and ${\bf s}$}
    \EndFor
\EndFor
\State \Return ${\bf w} = (\boldsymbol{\mu}, {\bf s})$, which defines the variational posterior $q(\boldsymbol{\theta} \mid {\bf w}) = \mathcal{N}\big(\boldsymbol{\mu}, \mathrm{diag}(e^{2{\bf s}})\big)$
\end{algorithmic}
\end{algorithm}

\noindent Adam-SGD is simple, inexpensive per iteration, and scales to models with many parameters. However, \emph{its gradients are noisy, so that convergence is typically slow, it often terminates at an iteration budget}, and its recorded training loss is a stochastic quantity that cannot certify stationarity.

\subsection{Sequential Sample Average Approximation and Second-Order Optimization} \label{sec:saa}

{\em It is important to highlight that the VI problem is a stochastic programming problem}; as such, one can rely on techniques from this field to facilitate its solution.  For instance, instead of fresh samples at every update, one can draw a bank of samples $\mathcal{E}_K = \{\boldsymbol{\epsilon}^{(k)}\}_{k=1}^{K}$ once and freeze it. The resulting function $F_K({\bf w}) = \mathcal{L}_K({\bf w}; \mathcal{E}_K)$ is a sample average approximation (SAA) of $\mathcal{L}({\bf w})$ \cite{kleywegt2002saa, shapiro2009lectures, kim2015saaguide}. Because the samples are fixed, \emph{$F_K$ is a deterministic and smooth function of ${\bf w}$, and its minimization is a nonlinear program (NLP)}:
\begin{equation}\label{eq:saa}
\hat{\bf w}_K \in \amin_{{\bf w} \in \mathbb{R}^{2p}} \; F_K({\bf w})
\end{equation}
Under mild conditions, the minimizers and the optimal values of \eqref{eq:saa} converge almost surely to those of the original problem as $K \to \infty$ \cite{shapiro2009lectures, kim2015saaguide}. The key advantage of \eqref{eq:saa} is that \emph{it can be solved with second-order methods, which exhibit fast (superlinear) local convergence and provide verifiable stationarity conditions}, and the same samples can be reused across many iterations \cite{giordano2024dadvi, burroni2023saa}. The price is that a finite bank introduces Monte Carlo approximation error: for small $K$, the optimizer can fit the sampling noise of the bank, which typically leads to underestimated posterior variances \cite{giordano2024dadvi, zimmermann2024visa}.

\subsubsection{Nested Sample Banks and Warm Starts} \label{sec:nested}

To balance the computational cost and the approximation error of the SAA, \emph{we solve a sequence of SAA problems with increasing sample sizes} $K_1 < K_2 < \cdots < K_L$ (where $L \in \mathbb{Z}_+$ is the number of stages) \cite{zimmermann2024visa, burroni2023saa}. The banks are nested, $\mathcal{E}_{K_1} \subset \mathcal{E}_{K_2} \subset \cdots \subset \mathcal{E}_{K_L}$ (i.e., the samples of a stage are retained in the next stage), and each stage is warm-started from the solution of the previous one:
\begin{equation}\label{eq:seq_saa}
\hat{\bf w}_{K_{\tau}} \in \amin_{{\bf w}} \; F_{K_{\tau}}({\bf w}) \quad \text{initialized at } \hat{\bf w}_{K_{\tau-1}}, \qquad \tau = 1,\dots,L
\end{equation}
where $\tau$ is the stage index and $\hat{\bf w}_{K_0}$ denotes the user-defined initial guess of the first stage. \emph{Small banks make early progress inexpensive, while the final (largest) bank controls the approximation error of the solution.} Intermediate stages are solved to a loose tolerance and the final stage to a tight tolerance. Because the solution of \eqref{eq:saa} is a deterministic function of the bank, its quality must be assessed independently: we use a separate monitoring bank to track progress and an additional audit bank, never used for optimization, to estimate the value of $\mathcal{L}$ at the final solutions together with a Monte Carlo standard error. Evaluating different solutions on the same audit bank also enables paired comparisons, which reduce the variance of the estimated differences.

\subsubsection{Trust-Region Method with Gauss-Newton Curvature} \label{sec:tr}

\emph{We solve each SAA subproblem with a trust-region method} \cite{conn2000trust, nocedal2006}. At iterate ${\bf w}_{n}$ (where $n \in \mathbb{Z}_+$ is the iteration counter), a quadratic model $Q_{n}$ of $F_K$ is minimized over the step ${\bf d}$ within a ball of radius $\Delta_{n} \in \mathbb{R}_+$ (the trust-region radius):
\begin{equation}\label{eq:tr}
\min_{{\bf d} \in \mathbb{R}^{2p}} \; Q_{n}({\bf d}) = F_K({\bf w}_{n}) + {\bf g}_{n}^{\top}{\bf d} + \frac{1}{2}{\bf d}^{\top}{\bf B}_{n}{\bf d} \qquad \text{s.t.} \quad \|{\bf d}\| \le \Delta_{n}
\end{equation}
where ${\bf g}_{n} = \nabla F_K({\bf w}_{n})$ and ${\bf B}_{n}$ is a curvature matrix. The step ${\bf d}_{n}$ that solves \eqref{eq:tr} is accepted (i.e., ${\bf w}_{n+1} = {\bf w}_{n} + {\bf d}_{n}$) if the ratio $\rho_{n} = [F_K({\bf w}_{n}) - F_K({\bf w}_{n}+{\bf d}_{n})]/[Q_{n}({\bf 0}) - Q_{n}({\bf d}_{n})]$ of the actual to the predicted reduction is sufficiently large, and $\Delta_{n}$ is expanded or contracted based on $\rho_{n}$. Unlike line-search Newton methods, \emph{trust-region methods do not require ${\bf B}_{n}$ to be positive definite and are robust to the ill-conditioning that is common in kinetic parameter estimation}.

To construct ${\bf B}_{n}$, we note that \eqref{eq:LK} can be written in residual form, where we denote the residual vector of sample $k$ as ${\bf e}^{(k)}$:
\begin{equation}\label{eq:residual}
F_K({\bf w}) = \frac{1}{K}\sum_{k=1}^{K}\frac{1}{2}\big\|{\bf e}^{(k)}({\bf w})\big\|^2 - {\bf 1}^{\top}{\bf s}, \qquad {\bf e}^{(k)}({\bf w}) = \begin{bmatrix} \big[\beta^{-1}\big({\bf y}_\omega - \hat{\bf y}_\omega(\boldsymbol{\theta}^{(k)})\big)\big]_{\omega \in \Omega} \\ \alpha^{-1}\boldsymbol{\theta}^{(k)} \end{bmatrix} \in \mathbb{R}^{|\Omega| n_y + p}
\end{equation}
with $\boldsymbol{\theta}^{(k)} = \boldsymbol{\mu} + e^{{\bf s}} \odot \boldsymbol{\epsilon}^{(k)}$, where $[\,\cdot\,]_{\omega \in \Omega}$ denotes the vector obtained by stacking its argument over all observations. The exact Hessian of $F_K$ is therefore:
\begin{equation}\label{eq:hessian}
\nabla^2 F_K({\bf w}) = \underbrace{\frac{1}{K}\sum_{k=1}^{K}{\bf E}^{(k)}({\bf w})^{\top}{\bf E}^{(k)}({\bf w})}_{{\bf B}_{\mathrm{GN}}({\bf w})} + \frac{1}{K}\sum_{k=1}^{K}\sum_{a=1}^{|\Omega| n_y + p} e^{(k)}_a({\bf w})\,\nabla^2 e^{(k)}_a({\bf w})
\end{equation}
where $e^{(k)}_a$ is the $a$-th element of the residual vector ${\bf e}^{(k)}$ and ${\bf E}^{(k)} = \nabla_{{\bf w}}{\bf e}^{(k)} \in \mathbb{R}^{(|\Omega| n_y + p)\times 2p}$ is the Jacobian of the residuals. Because the entropy term $-{\bf 1}^{\top}{\bf s}$ is linear in ${\bf w}$ under the log-standard-deviation parameterization \eqref{eq:qfamily}, it does not contribute to the Hessian. Consequently, \emph{the Gauss-Newton matrix ${\bf B}_{\mathrm{GN}}$ captures all of the curvature of $F_K$ except for the residual-weighted second derivatives of the residuals}, which are small when the model fits the data well. Furthermore, ${\bf B}_{\mathrm{GN}}$ is positive semidefinite by construction (and positive definite due to the prior residual), and it only requires first derivatives of the model predictions, which are already computed for the gradient. The residual Jacobians follow from the chain rule:
\begin{equation}\label{eq:jac}
{\bf E}^{(k)} = -\begin{bmatrix} \beta^{-1}{\bf J}(\boldsymbol{\theta}^{(k)}) \\ -\alpha^{-1}{\bf I} \end{bmatrix} \begin{bmatrix} {\bf I} & \mathrm{diag}\big(e^{{\bf s}} \odot \boldsymbol{\epsilon}^{(k)}\big) \end{bmatrix}
\end{equation}
where ${\bf J} = [{\bf J}_\omega]_{\omega \in \Omega}$ stacks the sensitivities of all predictions. In this work, ${\bf B}_{n} = {\bf B}_{\mathrm{GN}}({\bf w}_{n})$ and the trust-region subproblem \eqref{eq:tr} is solved nearly exactly. We refer to this approach as TR-SAA. For comparison, we also solve the same sequence of SAA problems with Adam using full (deterministic) gradients of $F_K$, with the Adam moments carried over between stages; we refer to this approach as Adam-SAA. \emph{Adam-SAA isolates the effect of the optimizer}, because it uses exactly the same objective, samples, warm-start schedule, and initialization as TR-SAA.

Algorithm \ref{alg:tr_saa} summarizes the TR-SAA implementation. In contrast to Algorithm \ref{alg:adam_sgd}, the samples are drawn once and reused (line 1), every iteration uses all the observations and all the samples of the current bank, the step is computed from first- and second-order information (lines 7-10), and \emph{every stage terminates when a stationarity tolerance on the gradient is met} (line 8). The gradient in line 7 follows from differentiating \eqref{eq:residual}, where the second term arises from the entropy. The acceptance and radius-update rules in lines 12-13 are those of the trust-region implementation that we use \cite{virtanen2020scipy}. As in Algorithm \ref{alg:adam_sgd}, the algorithm returns the estimates of the parameters and their uncertainty simultaneously, and the physics are enforced in the forward pass of every sample (line 6).

\subsubsection{Scalability} \label{sec:scalability}

\emph{The dominant cost of every method is the number of forward solutions of \eqref{eq:pcml} with sensitivities}: each evaluation of $F_K$ and $\nabla F_K$ requires $K$ such solutions (one per sample), which are independent and can be distributed across processors. TR-SAA additionally requires forming and factorizing the $2p \times 2p$ matrix ${\bf B}_{\mathrm{GN}}$, which is inexpensive for the moderate number of parameters typical of mechanistic models and PCML models with small ML components. 

\begin{algorithm}[htbp]
\caption{VI with a second-order method on sequential sample average approximations (TR-SAA)}
\label{alg:tr_saa}
\begin{algorithmic}[1]
\Require dataset $\mathcal{D} = \{(t_\omega, {\bf y}_\omega)\}_{\omega \in \Omega}$; standard deviations $\alpha$ (prior) and $\beta$ (noise); initial guess ${\bf w} = (\boldsymbol{\mu}, {\bf s})$; sample sizes $K_1 < \cdots < K_L$; gradient tolerances $\mathrm{tol}_1, \dots, \mathrm{tol}_L$; initial and maximum trust-region radii $\Delta_0$, $\Delta_{\max}$; maximum number of iterations per stage $n_{\max}$
\State Draw the largest bank $\mathcal{E}_{K_L} = \{\boldsymbol{\epsilon}^{(k)}\}_{k=1}^{K_L}$ with $\boldsymbol{\epsilon}^{(k)} \sim \mathcal{N}({\bf 0}, {\bf I})$; $\mathcal{E}_{K_\tau}$ is its first $K_\tau$ samples \Comment{frozen}
\For{stage $\tau = 1, \dots, L$}
    \State $K \gets K_\tau$, $\Delta \gets \Delta_0$ \Comment{warm start: ${\bf w}$ is the solution of the previous stage}
    \For{$n = 1, \dots, n_{\max}$}
        \State Compute the parameter samples $\boldsymbol{\theta}^{(k)} \gets \boldsymbol{\mu} + e^{{\bf s}} \odot \boldsymbol{\epsilon}^{(k)}$, $k = 1, \dots, K$ \Comment{reparameterization}
        \State Solve the PCML model \eqref{eq:pcml} and its sensitivities for each $\boldsymbol{\theta}^{(k)}$ to obtain the residuals ${\bf e}^{(k)}$ \eqref{eq:residual} and their Jacobians ${\bf E}^{(k)}$ \eqref{eq:jac} \Comment{forward pass}
        \State ${\bf g} \gets \dfrac{1}{K}\displaystyle\sum_{k=1}^{K} {\bf E}^{(k)\top}{\bf e}^{(k)} - \begin{bmatrix} {\bf 0} \\ {\bf 1} \end{bmatrix}$, \quad ${\bf B} \gets \dfrac{1}{K}\displaystyle\sum_{k=1}^{K} {\bf E}^{(k)\top}{\bf E}^{(k)}$ \Comment{gradient, GN matrix}
        \If{$\|{\bf g}\| \le \mathrm{tol}_\tau$} \textbf{break} \Comment{stationarity of the SAA problem}
        \EndIf
        \State Solve the trust-region subproblem \eqref{eq:tr} with radius $\Delta$ to obtain the step ${\bf d}$
        \State Compute the ratio $\rho$ of the actual to the predicted reduction of $F_K$
        \State \textbf{if} $\rho > 0.15$ \textbf{then} ${\bf w} \gets {\bf w} + {\bf d}$ \Comment{accept the step}
        \State \textbf{if} $\rho < 0.25$ \textbf{then} $\Delta \gets \Delta/4$; \textbf{else if} $\rho > 0.75$ and $\|{\bf d}\| = \Delta$ \textbf{then} $\Delta \gets \min\{2\Delta, \Delta_{\max}\}$
    \EndFor
\EndFor
\State Evaluate the objective at ${\bf w}$ on an independent audit bank \Comment{check of the SAA solution}
\State \Return ${\bf w} = (\boldsymbol{\mu}, {\bf s})$, which defines the variational posterior $q(\boldsymbol{\theta} \mid {\bf w}) = \mathcal{N}\big(\boldsymbol{\mu}, \mathrm{diag}(e^{2{\bf s}})\big)$
\end{algorithmic}
\end{algorithm}

For models with many parameters, ${\bf B}_{\mathrm{GN}}$ need not be formed explicitly: Gauss-Newton matrix-vector products can be computed with one forward-mode and one reverse-mode AD pass per sample, and the trust-region subproblem can be solved inexactly with truncated conjugate gradients \cite{steihaug1983, martens2010hessianfree}. Moreover, the sample-wise structure of \eqref{eq:residual} is amenable to parallel decomposition and Schur-complement strategies developed for large-scale parameter estimation \cite{zavala2008parallel}, and the NLP \eqref{eq:saa} can be embedded in equation-oriented modeling environments and solved with interior-point methods \cite{wachter2006ipopt, biegler2010nlp}. \emph{These features make the sequential SAA formulation a promising route to scalable second-order VI.} In contrast, first-order methods have a lower cost per iteration and a lower memory footprint, but their convergence rate is slower and their performance is sensitive to the learning rate.

\subsection{VI-PCML: Physics in the Forward Pass} \label{sec:vipcml}

The VI formulation in Sections \ref{sec:vi}-\ref{sec:saa} applies to any model \eqref{eq:pcml}; \emph{physics enter VI-PCML through the structure of the vector field ${\bf f}$ that is evaluated in the forward pass of every sample}. Consider a reaction network with $n_x$ species and $n_r$ reactions, with stoichiometric matrix ${\bf S} \in \mathbb{R}^{n_x \times n_r}$. We consider:
\begin{equation}\label{eq:hybrid}
\dot{\bf x}(t) = {\bf S}\left[{\bf f}_P\big({\bf x}(t); \boldsymbol{\theta}_P\big) + {\bf f}_{ML}\big({\bf x}(t); \boldsymbol{\theta}_{ML}\big)\right]
\end{equation}
where ${\bf f}_P: \mathbb{R}^{n_x} \to \mathbb{R}^{n_r}$ is the mechanistic (physics) model of the reaction rates parameterized by the physical parameters $\boldsymbol{\theta}_P \in \mathbb{R}^{p_P}$ (e.g., rate constants), ${\bf f}_{ML}: \mathbb{R}^{n_x} \to \mathbb{R}^{n_r}$ is an NN with parameters $\boldsymbol{\theta}_{ML} \in \mathbb{R}^{p_{ML}}$, and $p_P$ and $p_{ML}$ are the numbers of physical and NN parameters (so that $\boldsymbol{\theta} = (\boldsymbol{\theta}_P, \boldsymbol{\theta}_{ML})$ and $p = p_P + p_{ML}$). The NN ${\bf f}_{ML}$ is a correction of the rates that can account for unknown phenomena (e.g., coverage-dependent energetics or unmodeled transport effects). The model \eqref{eq:hybrid} is a NODE whose vector field is restricted to the range of ${\bf S}$. As a result, any linear conservation law ${\bf c}^{\top}{\bf x}(t) = \text{const.}$ (where ${\bf c} \in \mathbb{R}^{n_x}$ is a vector of coefficients) with ${\bf c}^{\top}{\bf S} = {\bf 0}$ (e.g., conservation of surface sites or of atoms) \emph{is satisfied exactly, for any value of $\boldsymbol{\theta}_P$ and $\boldsymbol{\theta}_{ML}$}, because $\frac{d}{dt}{\bf c}^{\top}{\bf x} = {\bf c}^{\top}{\bf S}[\cdot] = 0$. Throughout this work, we use the term \emph{PCML model} for a model that embeds an ML component within physics, and the term \emph{mechanistic model} for the special case with no ML component (all constitutive relations are postulated); the VI framework applies to both. Two limiting cases are of particular interest. When ${\bf f}_{ML} \equiv {\bf 0}$, \eqref{eq:hybrid} is a mechanistic model whose only learnable parameters are the physical parameters $\boldsymbol{\theta} = \boldsymbol{\theta}_P$, which corresponds to the maximum amount of embedded physics. At the other extreme, an unconstrained NODE $\dot{\bf x} = {\bf f}_{NN}({\bf x};\boldsymbol{\theta}_{ML})$ (in which the entire vector field is an NN ${\bf f}_{NN}$) discards the stoichiometric structure altogether, so that conservation laws are not enforced. Intermediate structures (e.g., NN corrections of selected rates) allow one to blend physical and ML components with different levels of physical fidelity.

The structure \eqref{eq:hybrid} is natural for reaction networks. More generally, \emph{PCML models combine exact balances with constitutive relations (e.g., rate laws, transport laws, or fouling laws), some of which are unknown or wrong}. We therefore also consider PCML models of the form:
\begin{equation}\label{eq:hybrid_general}
\dot{\bf x}(t) = {\bf f}_H\Big({\bf x}(t), {\bf m}\big({\bf x}(t), {\bf u};\boldsymbol{\theta}_{ML}\big); \boldsymbol{\theta}_P, {\bf u}\Big), \qquad {\bf m}(\cdot\,;\boldsymbol{\theta}_{ML}) = {\bf m}_{\mathrm{ref}} \odot \exp\Big(\kappa \tanh\big({\bf g}_{NN}(\cdot\,;\boldsymbol{\theta}_{ML})/\kappa\big)\Big)
\end{equation}
where ${\bf f}_H$ is the vector field of the model, which contains the balances and the known constitutive relations parameterized by $\boldsymbol{\theta}_P$, ${\bf u}$ denotes the known inputs (operating conditions) of the experiment, and ${\bf m} \in \mathbb{R}^{n_m}_+$ is a vector of $n_m$ positive closures (e.g., a rate constant or a specific fouling resistance). The closures are computed from the output of an NN ${\bf g}_{NN}$ with parameters $\boldsymbol{\theta}_{ML}$ and $n_m$ outputs, ${\bf m}_{\mathrm{ref}} \in \mathbb{R}^{n_m}_+$ is a vector of reference values, $\kappa \in \mathbb{R}_+$ is a bound, and the exponential and the hyperbolic tangent are applied element-wise. The model \eqref{eq:hybrid_general} is of the form \eqref{eq:pcml_dyn}, with a vector field that also depends on the inputs ${\bf u}$. The closures enter ${\bf f}_H$ as positive multipliers of mechanistic terms, as in the physics-constrained NODEs of Thompson et al. \cite{thompson2026pcnode}; thus, \emph{the physics determine the sign of every term and the conservation structure of the model, and the NN only determines the magnitude of the unknown relation}. The bounded transformation (we use $\kappa = 3$) keeps each closure within a factor $e^{\pm \kappa}$ of its reference value, which prevents runaway dynamics for extreme parameter samples.

In VI-PCML, the physics act as hard constraints in the forward pass: for every sample $\boldsymbol{\theta}^{(k)}$ drawn from $q$, the model (\eqref{eq:hybrid} or \eqref{eq:hybrid_general}) is integrated to obtain $\hat{\bf y}_\omega(\boldsymbol{\theta}^{(k)})$, so that \emph{every sampled trajectory satisfies the conservation laws exactly}. Both the training objective \eqref{eq:LK} and the posterior predictive distribution \eqref{eq:predictive} are thus built only from physically consistent trajectories. This is in contrast with soft-constrained approaches (e.g., Bayesian PINNs \cite{yang2021bpinn}), in which the physics are penalized in the loss and are satisfied only approximately. Moreover, the embedded physics restrict the hypothesis space, and VI quantifies this restriction through the width of the posterior and predictive distributions; comparing the uncertainty of models that embed different amounts of physics therefore measures the information contained in physical knowledge relative to that contained in the data.

\begin{figure}[htbp]
    \centering
    \includegraphics[width=0.99\textwidth]{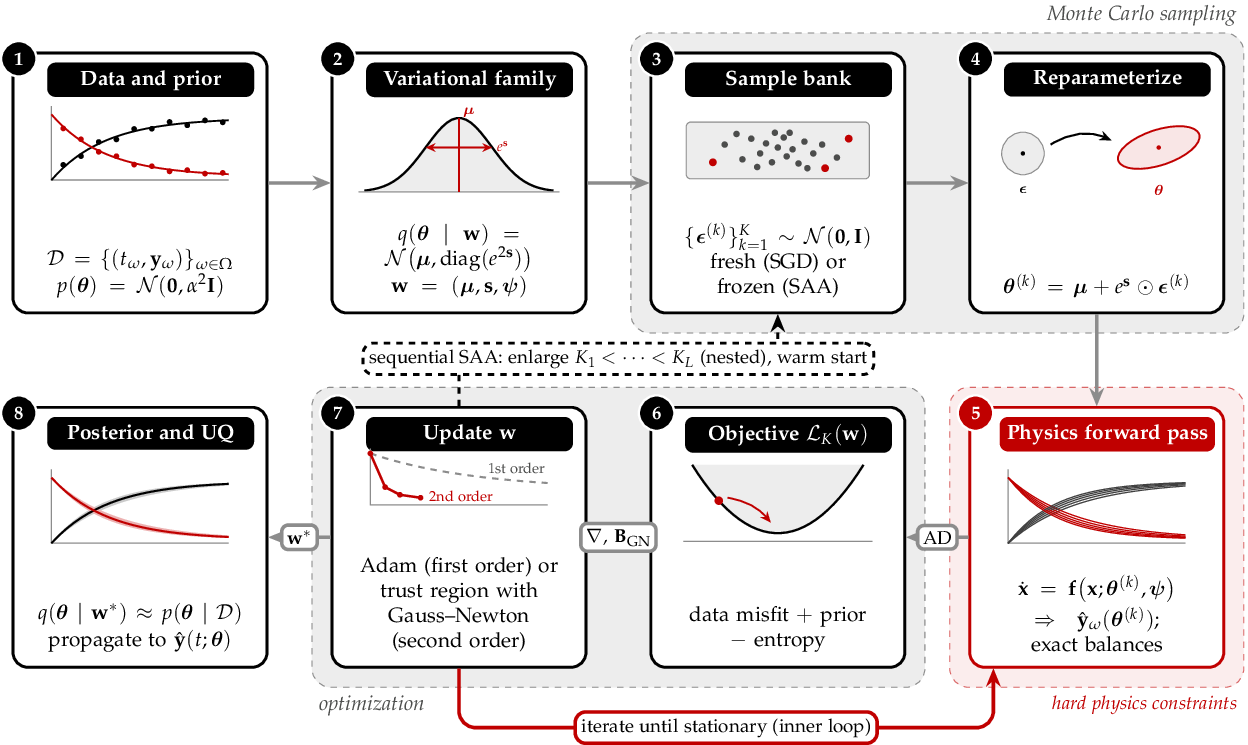}
    \caption{VI-PCML workflow. Parameter samples are drawn from the variational distribution and propagated through the physics-constrained model (forward pass), which also evaluates the embedded NN closure ${\bf m}_{\boldsymbol{\psi}} = {\bf m}(\cdot\,;\boldsymbol{\psi})$ when one is present. The reverse KL objective and its derivatives are computed by AD, and the variational parameters are updated with a first-order (Adam) or a second-order (trust-region) method. In the SAA variants, the bank is frozen within each stage and enlarged between stages.}
    \label{fig:workflow}
\end{figure}

Figure \ref{fig:workflow} summarizes the VI-PCML workflow. Starting from the data and the prior, the variational family is initialized and a bank of samples is drawn (fresh at every update for Adam-SGD, and frozen within each stage for SAA). The samples are mapped to parameter samples through \eqref{eq:reparam}, the model is integrated for every sample, and the objective \eqref{eq:LK} and its derivatives are computed by AD. The variational parameters are then updated with Adam or with the trust-region method; in the SAA variants, the bank is enlarged and the next stage is warm-started once the stationarity tolerance is met. $q(\boldsymbol{\theta} \mid {\bf w}^*)$ is then propagated through the model to obtain the posterior predictive distribution. Because a Gaussian $q$ can assign probability to nonphysical (e.g., negative) rate constants, we discard such samples in the MKM case study when propagating predictions (none were discarded), and we use the positivity-preserving log parameterization of Section \ref{sec:vi_hybrid} in the CSTR and membrane case studies (the Antoine constants of the VLE case study are not sign-constrained).

\subsubsection{PCML Models with NN Closures: VI over the Physical Parameters} \label{sec:vi_hybrid}

In PCML models with NN closures, the physical parameters $\boldsymbol{\theta}_P$ are the quantities of interest, whereas the NN parameters $\boldsymbol{\theta}_{ML}$ have no physical meaning and outnumber them. \emph{We therefore place the variational distribution over the physical parameters and estimate the NN parameters as point estimates}:
\begin{subequations}\label{eq:q_hybrid}
\begin{align}
q({\bf z}, \boldsymbol{\theta}_{ML}\mid{\bf w}) &= \mathcal{N}\big({\bf z} \mid \boldsymbol{\mu}, \mathrm{diag}(e^{2{\bf s}})\big)\,\delta\big(\boldsymbol{\theta}_{ML} - \boldsymbol{\psi}\big)\\
{\bf w} &= (\boldsymbol{\mu}, {\bf s}, \boldsymbol{\psi}) \in \mathbb{R}^{2p_P + p_{ML}}\\
z_j &= \log\big(\theta_{P,j}/\theta_{P,j}^{\mathrm{ref}}\big), \quad j = 1,\dots,p_P
\end{align}
\end{subequations}
where $\delta$ denotes the Dirac delta, $\boldsymbol{\psi} \in \mathbb{R}^{p_{ML}}$ is the point estimate of the NN parameters, ${\bf z} \in \mathbb{R}^{p_P}$ are the logarithms of the physical parameters scaled by the reference values $\boldsymbol{\theta}_P^{\mathrm{ref}} \in \mathbb{R}^{p_P}_+$, and the means and log standard deviations are $\boldsymbol{\mu}, {\bf s} \in \mathbb{R}^{p_P}$. The variational distribution and the priors are defined over ${\bf z}$, and \emph{the physical parameters $\theta_{P,j} = \theta_{P,j}^{\mathrm{ref}} e^{z_j}$ are positive and log-normally distributed}. 

We use the Gaussian priors ${\bf z}\sim\mathcal{N}({\bf 0},\alpha^2{\bf I})$ and $\boldsymbol{\theta}_{ML}\sim\mathcal{N}({\bf 0},\alpha_{ML}^2{\bf I})$, and, because the outputs of the CSTR, membrane, and VLE case studies have different units, we generalize the noise model \eqref{eq:noise} to $\boldsymbol{\varepsilon}_\omega \sim \mathcal{N}({\bf 0},\boldsymbol{\Sigma})$ with $\boldsymbol{\Sigma} = \mathrm{diag}(\beta_1^2,\ldots,\beta_{n_y}^2)$, where $\beta_j \in \mathbb{R}_+$ is the standard deviation of the measurement noise of output $j$ and $\alpha_{ML} \in \mathbb{R}_+$ is the standard deviation of the prior of the NN parameters. The SAA objective \eqref{eq:residual} then becomes:
\begin{equation}\label{eq:F_hybrid}
F_K({\bf w}) = \frac{1}{K}\sum_{k=1}^{K}\frac{1}{2}\big\|{\bf e}^{(k)}({\bf w})\big\|^2 + \frac{\|\boldsymbol{\psi}\|^2}{2\alpha_{ML}^2} - {\bf 1}^{\top}{\bf s}, \qquad {\bf e}^{(k)}({\bf w}) = \begin{bmatrix} \big[\boldsymbol{\Sigma}^{-1/2}\big({\bf y}_\omega - \hat{\bf y}_\omega({\bf z}^{(k)}, \boldsymbol{\psi})\big)\big]_{\omega \in \Omega} \\ \alpha^{-1}{\bf z}^{(k)} \end{bmatrix}
\end{equation}
with ${\bf z}^{(k)} = \boldsymbol{\mu} + e^{{\bf s}} \odot \boldsymbol{\epsilon}^{(k)}$ and $\boldsymbol{\epsilon}^{(k)} \sim \mathcal{N}({\bf 0},{\bf I})$, where $\hat{\bf y}_\omega({\bf z}, \boldsymbol{\psi})$ denotes the model prediction for the physical parameters that correspond to ${\bf z}$ and for the NN parameters $\boldsymbol{\psi}$, and $\boldsymbol{\Sigma}^{-1/2} = \mathrm{diag}(\beta_1^{-1},\ldots,\beta_{n_y}^{-1})$. 

Because the point mass contributes no entropy that depends on ${\bf w}$, \eqref{eq:F_hybrid} is the reverse KL objective with respect to the physical parameters and a MAP objective with respect to the NN parameters, averaged over the variational distribution of the physical parameters; in other words, \emph{the NN is trained to fit the data over the whole range of plausible physical parameters, not only at their mean}. The structure of \eqref{eq:residual} is preserved: the objective is a sum of squared residuals, plus a quadratic term in $\boldsymbol{\psi}$, minus a term that is linear in ${\bf s}$. Consequently, the Gauss-Newton matrix is:
\begin{equation}\label{eq:gn_hybrid}
{\bf B}_{\mathrm{GN}}({\bf w}) = \frac{1}{K}\sum_{k=1}^{K}{\bf E}^{(k)}({\bf w})^{\top}{\bf E}^{(k)}({\bf w}) + \mathrm{blkdiag}\big({\bf 0}, {\bf 0}, \alpha_{ML}^{-2}{\bf I}\big)
\end{equation}
where ${\bf E}^{(k)} = \nabla_{{\bf w}}{\bf e}^{(k)} \in \mathbb{R}^{(|\Omega| n_y + p_P) \times (2p_P + p_{ML})}$ is the Jacobian of the residuals, and the three blocks of the block-diagonal matrix have dimensions $p_P$, $p_P$, and $p_{ML}$ (corresponding to $\boldsymbol{\mu}$, ${\bf s}$, and $\boldsymbol{\psi}$); the columns of ${\bf E}^{(k)}$ that correspond to $\boldsymbol{\psi}$ contain the sensitivities of the predictions with respect to the NN parameters. As before, the entropy term does not contribute to the Hessian, and the remaining curvature is that of the residuals; \emph{the TR-SAA algorithm of Section \ref{sec:tr} therefore applies without modification}. For the small NNs used here, ${\bf E}^{(k)}$ is computed efficiently by forward-mode AD through the ODE solver; for larger NNs, the Hessian-free strategies discussed in Section \ref{sec:scalability} apply.

With point estimates of the NN parameters, the predictive distribution reflects only the uncertainty of the physical parameters, conditional on the learned closure. This is appropriate when the physical parameters are the quantities of interest, but \emph{it underestimates the predictive uncertainty at conditions where the closure itself is uncertain (e.g., away from the training data)}. When the uncertainty of the closure is also of interest, the variational family can be extended to a mean-field Gaussian over $({\bf z}, \boldsymbol{\theta}_{ML})$: the prior on the NN parameters then enters the residuals as $\alpha_{ML}^{-1}\boldsymbol{\theta}_{ML}^{(k)}$, the entropy term becomes $-{\bf 1}^{\top}{\bf s}$ over all $p_P + p_{ML}$ log standard deviations, and the same algorithm applies with $2(p_P + p_{ML})$ variables. We compare both variants in Sections \ref{sec:res_cstr} and \ref{sec:res_vle}.

\section{Case Studies} \label{sec:case_study}

We consider four case studies. In the first (Section \ref{sec:case_mkm}), the physics are fully known and only the kinetic parameters are uncertain. In the second and third (Sections \ref{sec:case_cstr} and \ref{sec:case_membrane}), part of the physics is unknown, and an NN learns the missing constitutive relation within exact balances. In the fourth (Section \ref{sec:case_vle}), the standard physics are wrong or partially wrong (an ideal or a symmetric solution model for a mixture that forms an azeotrope), so that an ML component is needed; this case study also extends the scope to a steady-state (algebraic) model. \emph{All case studies use synthetic data generated from a known ground truth, so that the estimated posteriors can be assessed against the true parameters.} The case studies use the standard notation of their application domains, and some symbols are therefore reused with a meaning that differs from that of Section \ref{sec:method}; the meaning is always defined where the symbol is introduced. In the MKM, $S$ denotes a free surface site (the bold symbol ${\bf S}$ is the stoichiometric matrix). In the CSTR, $T$ denotes the reactor temperature (and not the final time), $q$ denotes the volumetric flow rate (and not the variational density), and $c$ denotes the heat-removal coefficient (the bold symbol ${\bf c}$ is the vector of coefficients of a conservation law). In the membrane process, $J$ denotes the permeate flux (the bold symbol ${\bf J}_\omega$ denotes the sensitivities), $\alpha(\cdot)$ denotes the specific fouling resistance (the prior standard deviation $\alpha$ always appears without an argument), $c_p$ denotes the permeate concentration, $A$ denotes the membrane area, $B$ denotes the solute permeance, and $V$ denotes the volume of the feed tank. In the VLE model, $x_1$ and $y_1$ denote liquid and vapor mole fractions (the bold symbols ${\bf x}$ and ${\bf y}$ denote states and outputs), $P$ denotes the pressure, $\gamma_i$ denote activity coefficients, and $A_i$, $B_i$, $C_i$ denote Antoine constants.

\subsection{Microkinetic Modeling of CO Oxidation} \label{sec:case_mkm}

We consider the catalytic oxidation of carbon monoxide to carbon dioxide on a transition metal surface (e.g., Pt, Pd, or Rh), which is one of the classic examples in heterogeneous catalysis and a key reaction in automotive catalytic converters \cite{engel1979co, ertl2008nobel, dey2021co}. We use a simplified Langmuir-Hinshelwood mechanism consisting of four elementary steps:
\begin{subequations}\label{eq:mech}
\begin{align}
\mathrm{CO(g)} + S &\xrightarrow{k_1} \mathrm{CO}^* & r_1 &= k_1\,\phi_S \\
\mathrm{O_2(g)} + 2S &\xrightarrow{k_2} 2\,\mathrm{O}^* & r_2 &= k_2\,\phi_S^2 \\
\mathrm{CO}^* + \mathrm{O}^* &\xrightarrow{k_3} \mathrm{CO_2}^* + S & r_3 &= k_3\,\phi_{CO}\,\phi_O \\
\mathrm{CO_2}^* &\xrightarrow{k_4} \mathrm{CO_2(g)} + S & r_4 &= k_4\,\phi_{CO_2}
\end{align}
\end{subequations}
where $k_j$ and $r_j$ are the rate constant and the rate of step $j$, $S$ denotes a free surface site, (g) denotes a gas-phase species, the superscript $*$ denotes an adsorbed species, and $\phi_i \in [0,1]$ denotes the fractional surface coverage of species $i$. The steps correspond to the molecular adsorption of CO, the dissociative adsorption of O$_2$, the surface reaction between adsorbed CO and adsorbed O, and the desorption of CO$_2$. The partial pressures of the gas-phase species are assumed constant and are absorbed into the effective adsorption rate constants $k_1$ and $k_2$. The state vector is ${\bf x} = [\phi_{CO}\;\, \phi_O\;\, \phi_{CO_2}\;\, \phi_S]^{\top}$ and the vector of physical parameters is $\boldsymbol{\theta} = [k_1\;\, k_2\;\, k_3\;\, k_4]^{\top}$, so that $n_x = 4$ and $p = 4$. The MKM is:
\begin{equation}\label{eq:mkm}
\dot{\bf x} = {\bf S}\,{\bf f}_P({\bf x};\boldsymbol{\theta}), \qquad
{\bf S} = \begin{bmatrix} 1 & 0 & -1 & 0 \\ 0 & 2 & -1 & 0 \\ 0 & 0 & 1 & -1 \\ -1 & -2 & 1 & 1 \end{bmatrix}, \qquad
{\bf f}_P = \begin{bmatrix} r_1 \\ r_2 \\ r_3 \\ r_4 \end{bmatrix} = \begin{bmatrix} k_1\phi_S \\ k_2\phi_S^2 \\ k_3\phi_{CO}\phi_O \\ k_4\phi_{CO_2} \end{bmatrix}
\end{equation}
which yields $\dot{\phi}_{CO} = k_1\phi_S - k_3\phi_{CO}\phi_O$, $\dot{\phi}_{O} = 2k_2\phi_S^2 - k_3\phi_{CO}\phi_O$, $\dot{\phi}_{CO_2} = k_3\phi_{CO}\phi_O - k_4\phi_{CO_2}$, and $\dot{\phi}_{S} = -k_1\phi_S - 2k_2\phi_S^2 + k_3\phi_{CO}\phi_O + k_4\phi_{CO_2}$. Every column of ${\bf S}$ sums to zero (i.e., ${\bf 1}^{\top}{\bf S} = {\bf 0}$), so that \emph{the total site balance $\phi_{CO} + \phi_O + \phi_{CO_2} + \phi_S = 1$ is preserved exactly for any value of the rate constants}, provided that the initial coverages sum to one. The model \eqref{eq:mkm} is the special case of \eqref{eq:hybrid} with ${\bf f}_{ML} \equiv {\bf 0}$: all the equations are mechanistic, no NN is embedded in the model, and VI learns the distribution of the rate constants. An NN appears only in the data-driven baseline against which we compare (Section \ref{sec:res_node}), in which the entire right-hand side ${\bf S}\,{\bf f}_P$ is replaced by an NN, $\dot{\bf x} = {\bf f}_{NN}({\bf x};\boldsymbol{\theta}_{ML})$, so that neither the rate laws nor the stoichiometry are used. We consider an initially clean surface, ${\bf x}_0 = [0\;\,0\;\,0\;\,1]^{\top}$.

\subsubsection{Synthetic Measurements} \label{sec:data}

To assess the estimated posteriors against a known ground truth, we generate synthetic measurements by integrating \eqref{eq:mkm} with the rate constants $\boldsymbol{\theta}^{\mathrm{true}} = [0.5\;\,0.2\;\,0.7\;\,0.8]^{\top}$ (in reciprocal time units of the nondimensional time) over $t \in [0,10]$ with tight integration tolerances. All four coverages are observed (${\bf h}({\bf x}) = {\bf x}$, $n_y = 4$) at 30 equally spaced time instants, and independent Gaussian noise with standard deviation $\beta = 0.04$ is added to the simulated coverages. The initial condition is known and noise-free, and is therefore excluded from the likelihood, which leaves $|\Omega| = 29$ observations. We use a weakly informative prior with $\alpha = 10$, and we treat $\beta$ as known.

\subsubsection{From Parametric to Predictive Uncertainty} \label{sec:param_to_pred}

\begin{figure}[htbp]
    \centering
    \includegraphics[width=0.85\textwidth]{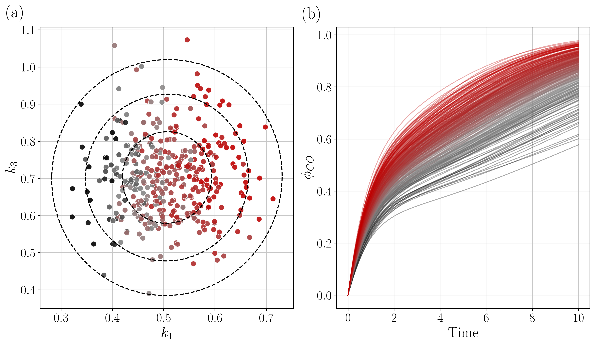}
    \caption{Parametric uncertainty translates into predictive uncertainty. (a) Samples of the rate constants $(k_1, k_3)$ with $50\%$, $90\%$, and $99\%$ Gaussian confidence ellipses. (b) CO coverage trajectories predicted by the MKM \eqref{eq:mkm} for each sample. Colors encode the CO coverage at the final time (black: low; red: high).}
    \label{fig:mkm}
\end{figure}

In MKMs, uncertainty in the parameters translates into uncertainty in the predictions in a nonlinear and nonuniform manner. Figure \ref{fig:mkm} illustrates this behavior by propagating an illustrative distribution of rate constants (400 samples of a log-normal distribution centered at $\boldsymbol{\theta}^{\mathrm{true}}$, with multiplicative spreads of $15$-$20\%$) through \eqref{eq:mkm}. The predicted CO coverage is far more sensitive to $k_1$ than to $k_3$: the normalized sensitivity of $\phi_{CO}(t=10)$ to $k_1$ ($+0.37$) is about five times larger than that to $k_3$ ($+0.07$), while those to $k_2$ and $k_4$ are $-0.19$ and $+0.035$. The adsorption steps control the initial occupation of free sites, whereas the surface reaction and desorption steps control the subsequent turnover. This suggests that \emph{some parameters can be estimated more reliably from coverage data than others, which is precisely the type of information that a posterior density provides}.

In practice, these difficulties are compounded \cite{motagamwala2021mkm, matera2019progress}: kinetic parameters are estimated from density functional theory (DFT) calculations with errors of approximately $0.1$-$0.2$ eV or from semi-empirical correlations; real catalysts restructure under reaction conditions and exhibit coverage-dependent energetics that are neglected in mean-field models \cite{chen2021ptco}; the differential equations are stiff, which makes repeated simulation (as required by MCMC) expensive; and the parameters are often correlated and only partially identifiable \cite{sutton2016correlated, medford2014reliability}. The simple mechanism \eqref{eq:mech} \emph{allows us to assess VI-PCML against a known ground truth while retaining the key features of these systems} (nonlinear coverage dependence, coupled adsorption-reaction-desorption dynamics, and an exact conservation law).

\subsection{CSTR with Unknown Kinetics} \label{sec:case_cstr}

We consider a jacketed CSTR in which a first-order exothermic reaction $\mathrm{A} \rightarrow \mathrm{B}$ takes place. The state vector is ${\bf x} = [C_A\;\, T]^{\top}$ (concentration of A and reactor temperature), and the input is the coolant temperature $T_c$. The material and energy balances are:
\begin{subequations}\label{eq:cstr}
\begin{align}
\dot C_A &= \frac{q}{V}\big(C_{Af} - C_A\big) - r \\
\dot T &= \frac{q}{V}\big(T_f - T\big) + b\,r + c\,\big(T_c - T\big), \qquad r = k(T)\,C_A
\end{align}
\end{subequations}
where $r$ is the reaction rate, $k(T)$ is the rate constant, $q$ is the volumetric flow rate, $V$ is the reactor volume, $q/V = 1$ min$^{-1}$ is the inverse residence time, $C_{Af} = 1$ mol/L and $T_f = 350$ K are the feed concentration and temperature, $b = (-\Delta H)/(\rho c_p)$ is the adiabatic temperature-rise coefficient, and $c = UA/(V\rho c_p)$ is the heat-removal coefficient. Here, $\Delta H$ is the heat of reaction, $\rho$ and $c_p$ are the density and the heat capacity of the reacting mixture, $U$ is the overall heat-transfer coefficient, and $A$ is the heat-transfer area. The balances \eqref{eq:cstr} are exact, and $\boldsymbol{\theta}_P = [b\;\, c]^{\top}$ are the first-principles parameters of interest: together, they determine the adiabatic temperature rise and the heat-removal capacity of the reactor, which are central to reactor design and thermal safety. \emph{The temperature dependence of the rate constant $k(T)$ is unknown.} To generate data, we use $b = 209.2$ K L/mol and $c = 2.092$ min$^{-1}$, and a rate constant that combines Arrhenius kinetics with a reversible loss of catalyst activity at high temperature (e.g., by sintering or poisoning \cite{bartholomew2001deactivation}):
\begin{equation}\label{eq:cstr_truth}
k(T) = 1.6\,k_0\,e^{-E/T}\left[1 + e^{(T - T_d)/\Delta_d}\right]^{-1}
\end{equation}
where $k_0 = 7.2 \times 10^{10}$ min$^{-1}$ is the pre-exponential factor, $E = 8{,}750$ K is the activation energy divided by the gas constant, $T_d = 325$ K is the temperature at which half of the activity is lost, and $\Delta_d = 3$ K is the width of the deactivation transition. \emph{A single Arrhenius law therefore misrepresents the kinetics over the operating range.} The reactor starts at the steady state for $T_c = 290$ K, and three step tests to $T_c \in \{286, 294, 300\}$ K are performed for 8 min. Both states are measured every 0.4 min (20 time points per test, i.e., 120 measured values in total) with noise standard deviations of $\beta_1 = 0.005$ mol/L and $\beta_2 = 0.5$ K. Predictions are evaluated at held-out coolant temperatures, $T_c \in \{284, 288, 292, 297\}$ K (interpolation) and $T_c \in \{280, 302\}$ K (extrapolation).

\emph{The NN enters the PCML model at a single place: the unknown rate constant $k(T)$ in the reaction rate.} The PCML model keeps the balances \eqref{eq:cstr} exactly as they are, and replaces only the rate constant by a positive NN closure of the form \eqref{eq:hybrid_general}:
\begin{equation}\label{eq:cstr_nn}
r = \underbrace{k_{NN}\big(T; \boldsymbol{\theta}_{ML}\big)}_{\text{NN closure}}\;\underbrace{C_A}_{\text{physics}}, \qquad k_{NN} = k_{\mathrm{ref}}\exp\Big(3\tanh\big(g_{NN}(v;\boldsymbol{\theta}_{ML})/3\big)\Big)
\end{equation}
where $g_{NN}$ is a scalar NN, $k_{\mathrm{ref}} = e^{-2}$ min$^{-1}$ is a reference value, and the scaled inverse temperature $v = (1000/T - 3.1)/0.05$ is the NN input. The physics state that the reaction is first order in A and that the same rate enters the material and energy balances; \emph{the NN learns how the rate constant depends on temperature, and no functional form (such as the Arrhenius law) is assumed}. The NN has one hidden layer with 8 hyperbolic tangent neurons ($p_{ML} = 25$), and its output layer is initialized at zero. Because the same rate $r$ enters both balances, the relation $\dot T - \frac{q}{V}(T_f - T) - c(T_c - T) = b\,\big[\frac{q}{V}(C_{Af} - C_A) - \dot C_A\big]$ holds exactly for any NN. VI is applied to ${\bf z} = [\log(b/200)\;\, \log(c/2)]^{\top}$, so that the optimization problem has 29 variables. We compare the PCML model against two baselines: (i) a mechanistic model with an Arrhenius rate constant, $k(T) = \exp\big(\log k_{320} - E\,(1/T - 1/320)\big)$ (where $k_{320}$ is the rate constant at 320 K), with VI over the four parameters $[\log(b/200)\;\, \log(c/2)\;\, \log k_{320}\;\, \log(E/8000)]^{\top}$; and (ii) an ensemble of 10 unconstrained NODEs, $\dot{\bf x} = {\bf f}_{NN}(C_A, T, T_c;\boldsymbol{\theta}_{ML})$ with one hidden layer of 16 neurons (98 parameters, with scaled inputs and outputs), trained with Adam (learning rate $0.01$, $1{,}500$ iterations) from different random initializations on the same data. We also solve the PCML problem with a mean-field Gaussian over both the physical and the NN parameters (Section \ref{sec:vi_hybrid}), warm-started from the solution with point-estimated NN parameters. Finally, as a reference that is not available in practice, we apply VI to $b$ and $c$ in the model with the true rate constant \eqref{eq:cstr_truth}; its posterior shows what the data alone can tell about the physical parameters.

\subsection{Membrane Filtration with Fouling} \label{sec:case_membrane}

We consider a batch crossflow membrane filtration process operated at a constant transmembrane pressure $\Delta P$: the feed solution is recirculated from a stirred tank through the membrane module, the permeate is withdrawn, and foulants accumulate on the membrane \cite{mulder1996membrane, guo2012fouling}. The state vector is ${\bf x} = [V\;\, c_b\;\, R_f]^{\top}$ (tank volume, feed concentration, and fouling resistance), and the measured outputs are the permeate flux $J$ and the permeate concentration $c_p$. The flux follows the resistance-in-series law with an osmotic back-pressure, and solute passage follows the solution-diffusion model \cite{wijmans1995sd}:
\begin{equation}\label{eq:mem_flux}
J = \frac{\Delta P - \gamma\,(c_b - c_p)}{R_m + R_f}, \qquad c_p = \frac{B\,c_b}{J + B}
\end{equation}
where $R_m$ is the hydraulic resistance of the clean membrane, $\gamma$ is the osmotic (van 't Hoff) coefficient, and $B$ is the solute permeance; \eqref{eq:mem_flux} yields a quadratic equation for $J$, whose positive root is used. The volume and solute balances of the feed tank and the fouling dynamics are:
\begin{equation}\label{eq:mem_bal}
\dot V = -A\,J, \qquad \dot c_b = \frac{A\,J}{V}\big(c_b - c_p\big), \qquad \dot R_f = \alpha(\cdot)\,J\,c_b, \qquad R_f(0) = 0
\end{equation}
where $A = 0.5$ m$^2$ is the membrane area, $V(0) = 50$ L, and $\alpha$ is the specific fouling resistance: foulants reach the membrane by convection ($J c_b$), and $\alpha$ describes how strongly they resist flow. We use units of L m$^{-2}$ h$^{-1}$ (LMH) for $J$, bar for pressures, g/L for concentrations, bar/LMH for resistances, and h for time. The parameters $\boldsymbol{\theta}_P = [R_m\;\, \gamma\;\, B]^{\top}$ characterize the membrane and the solution and are the quantities of interest, \emph{whereas the fouling law is unknown}. To generate data, we use $R_m = 0.20$ bar/LMH, $\gamma = 0.75$ bar L/g, $B = 1.2$ LMH, and a specific fouling resistance that combines fast, saturating pore blocking with slower, pressure-dependent cake growth \cite{field1995critical, guo2012fouling}:
\begin{equation}\label{eq:mem_truth}
\alpha(R_f, \Delta P) = 1.2 \times 10^{-4}\,(\Delta P/15)^{0.8} + 1.5 \times 10^{-3}\,e^{-R_f/0.02}
\end{equation}
Six training runs at $\Delta P \in \{10, 15, 20\}$ bar and $c_b(0) \in \{3, 6\}$ g/L are performed for 1.5 h, and $J$ and $c_p$ are measured every 3 min (372 measured values) with noise levels of $\beta_1 = 1$ LMH and $\beta_2 = 0.01$ g/L. Predictions are evaluated at three held-out runs with $(\Delta P, c_b(0)) = (12.5, 4.5)$ (interpolation), $(17.5, 7.5)$ (extrapolation in feed concentration), and $(25, 4)$ (extrapolation in pressure).

\emph{The NN enters the PCML model at a single place: the unknown specific fouling resistance $\alpha(\cdot)$ in the fouling dynamics of \eqref{eq:mem_bal}.} The PCML model keeps the flux and solute-passage laws \eqref{eq:mem_flux} and the balances \eqref{eq:mem_bal} exactly as they are, and replaces only $\alpha(\cdot)$ by a positive NN closure of the form \eqref{eq:hybrid_general}:
\begin{equation}\label{eq:mem_nn}
\dot R_f = \underbrace{\alpha_{NN}\big(J, c_b, R_f, \Delta P; \boldsymbol{\theta}_{ML}\big)}_{\text{NN closure}}\;\underbrace{J\,c_b}_{\text{physics}}, \qquad \alpha_{NN} = \alpha_{\mathrm{ref}}\exp\Big(3\tanh\big(g_{NN}({\bf v};\boldsymbol{\theta}_{ML})/3\big)\Big)
\end{equation}
where $g_{NN}$ is a scalar NN, $\alpha_{\mathrm{ref}} = 4 \times 10^{-4}$ is a reference value, and ${\bf v} = [(J - 40)/20\;\, (c_b - 6)/4\;\, R_f/0.05\;\, (\Delta P - 15)/5]^{\top}$ is the vector of scaled NN inputs (the flux, the feed concentration, the fouling resistance, and the transmembrane pressure). In other words, the physics state that foulants reach the membrane at the rate $J c_b$, and \emph{the NN learns how strongly the deposited foulants resist flow as a function of the state of the process}; no functional form (such as \eqref{eq:mem_truth}) is assumed for this relation. The NN has one hidden layer with 8 hyperbolic tangent neurons ($p_{ML} = 49$ parameters), and its output layer is initialized at zero (so that $\alpha_{NN} = \alpha_{\mathrm{ref}}$ at the start of training). Because $\alpha > 0$, the fouling resistance can only increase and the flux remains positive, and the volume and solute balances hold exactly for any NN. VI is applied to ${\bf z} = [\log(R_m/0.2)\;\, \log(\gamma/0.75)\;\, \log B]^{\top}$, so that the optimization problem has 55 variables. We compare the PCML model against (i) the classical cake-filtration model with a constant specific resistance $\alpha$, with VI over $[\log(R_m/0.2)\;\, \log(\gamma/0.75)\;\, \log B\;\, \log(\alpha/\alpha_{\mathrm{ref}})]^{\top}$; and (ii) an ensemble of 10 unconstrained NODEs that learn the outputs ${\bf y} = [J\;\, c_p]^{\top}$ directly, $\dot{\bf y} = {\bf f}_{NN}({\bf y};\boldsymbol{\theta}_{ML})$, with $\Delta P$ and $c_b(0)$ as additional inputs and one hidden layer of 16 neurons (114 parameters), initialized at the first measurement of each run and trained with Adam (learning rate $0.01$, $2{,}000$ iterations) from different random initializations. As for the CSTR, we also apply VI to the model with the true fouling law \eqref{eq:mem_truth} as a reference.

\subsection{Vapor-Liquid Equilibrium of a Non-ideal Mixture} \label{sec:case_vle}

The fourth case study is a steady-state (algebraic) model, and \emph{it illustrates that the framework is not restricted to dynamic models}. We consider the isobaric vapor-liquid equilibrium (VLE) of the binary mixture ethanol (1)-water (2), which is strongly non-ideal and forms an azeotrope. Each observation $\omega$ is an equilibrium experiment at a pressure $P$ and a liquid mole fraction $x_1$, in which the bubble-point temperature $T$ and the vapor mole fraction $y_1$ are measured. At low pressure, the equilibrium conditions are given by the modified Raoult's law \cite{smith2005introduction}:
\begin{equation}\label{eq:vle}
y_i\,P = x_i\,\gamma_i(x_1, T)\,P_i^{\mathrm{sat}}(T), \quad i = 1, 2, \qquad y_1 + y_2 = 1, \qquad \ln P_i^{\mathrm{sat}}(T) = A_i - \frac{B_i}{T + C_i}
\end{equation}
where $\gamma_i$ are the activity coefficients and the vapor pressures follow the Antoine equation (kPa and $^{\circ}$C). For given $x_1$ and $P$, \eqref{eq:vle} is a system of algebraic equations of the form \eqref{eq:pcml} with states ${\bf x}_\omega = [T\;\, y_1]^{\top}$, which we solve with Newton's method; derivatives are propagated through the Newton iterations by AD. The activity coefficients derive from the molar excess Gibbs energy $g^E$:
\begin{equation}\label{eq:vle_ge}
\ln\gamma_1 = g + (1 - x_1)\,\frac{\partial g}{\partial x_1}, \qquad \ln\gamma_2 = g - x_1\,\frac{\partial g}{\partial x_1}, \qquad g = \frac{g^E}{RT}
\end{equation}
Any pair of activity coefficients obtained from \eqref{eq:vle_ge} satisfies the Gibbs-Duhem equation exactly. The physical parameters are the Antoine constants $\boldsymbol{\theta}_P = [A_1\;\, A_2]^{\top}$, which set the pure-component vapor pressures ($B_i$ and $C_i$ are fixed at their literature values \cite{smith2005introduction}), and \emph{the excess Gibbs energy model is unknown}. To generate data, we use the Antoine constants of \cite{smith2005introduction} ($A_1 = 16.8958$, $A_2 = 16.3872$) and the NRTL model \cite{renon1968nrtl} with $\tau_{12} = -0.8009 + 246.18/T$, $\tau_{21} = 3.4578 - 586.08/T$ ($T$ in K), and $\alpha_{12} = 0.3$, which are representative of literature values for ethanol-water. With these values, the model places the azeotrope at $x_1 = 0.898$ and $78.0$ $^{\circ}$C at $101.3$ kPa, close to that of the real mixture (about $0.89$); the data are thus representative of, but not identical to, the real mixture. Three training experiments at $P \in \{40, 101.3, 200\}$ kPa with 16 liquid compositions each ($x_1$ from $0.03$ to $0.97$) give 96 measured values, with noise standard deviations of $\beta_1 = 0.1$ K and $\beta_2 = 0.005$. We predict at $P \in \{70, 150\}$ kPa (interpolation) and $P \in \{20, 400\}$ kPa (extrapolation); the design quantity is the azeotropic composition $x_1^{az}$ (at which $y_1 = x_1$), which limits the purity that distillation can reach.

\emph{Here, the physics are wrong or partially wrong unless an ML component is added.} Raoult's law ($\gamma_i = 1$) cannot produce an azeotrope, and the one-parameter Margules model ($g = a\,x_1 x_2$), which we take as the mechanistic model, is symmetric in composition, whereas the mixture is not. The NN enters the PCML model at a single place, the excess Gibbs energy:
\begin{equation}\label{eq:vle_nn}
g = \underbrace{x_1\,(1 - x_1)}_{\text{physics}}\;\underbrace{g_{NN}\big(x_1, T; \boldsymbol{\theta}_{ML}\big)}_{\text{NN closure}}
\end{equation}
The factor $x_1(1-x_1)$ enforces $\gamma_i = 1$ for the pure components, the activity coefficients are obtained from \eqref{eq:vle_nn} by AD through \eqref{eq:vle_ge} (so that the Gibbs-Duhem equation holds for any NN, as in \cite{rittig2023gibbs}), and \emph{the phase-equilibrium conditions \eqref{eq:vle} are solved exactly for every Monte Carlo sample}. Unlike the closures of the CSTR and membrane models, this closure is not bounded by the transformation in \eqref{eq:hybrid_general}; the physical structure is provided by the factor $x_1(1-x_1)$ and by the derivation of the activity coefficients from $g^E$. The NN has inputs ${\bf v} = [2x_1 - 1\;\, (T - 80)/40]^{\top}$ and one hidden layer with 8 hyperbolic tangent neurons ($p_{ML} = 33$). VI is applied to ${\bf z} = [A_1 - 16.5\;\, A_2 - 16.5]^{\top}$. We compare the PCML model with VI over $\boldsymbol{\theta}_P$ (37 variables) and with VI over $\boldsymbol{\theta}_P$ and the NN parameters (70 variables) against (i) the Margules model, with VI over $[A_1\;\, A_2\;\, a]^{\top}$; (ii) Raoult's law, with VI over $\boldsymbol{\theta}_P$; (iii) an ensemble of 10 unconstrained NNs that map $(x_1, P)$ to $(T, y_1)$ directly (two hidden layers of 16 neurons, trained with Adam); and (iv) a reference model with the true (NRTL) activity coefficients.

\section{Results and Discussion} \label{sec:results}

We present the results for the MKM (Section \ref{sec:res_mkm}), the CSTR (Section \ref{sec:res_cstr}), the membrane process (Section \ref{sec:res_membrane}), and the VLE model (Section \ref{sec:res_vle}), and we summarize the computing times and the consistency of the uncertainty estimates in Section \ref{sec:res_summary}. VI-PCML was implemented in Python using JAX \cite{jax2018github} for AD through an adaptive ODE solver and SciPy \cite{virtanen2020scipy} for the trust-region method. The CSTR and membrane models are integrated with the Diffrax library \cite{kidger2021diffrax} (explicit Runge-Kutta method of Tsitouras \cite{tsitouras2011rk} with adaptive step size), with relative and absolute tolerances of $10^{-7}$ and $10^{-9}$ for the CSTR models and $10^{-9}$ and $10^{-11}$ for the membrane models. The VLE equations are solved with 25 Newton iterations, through which derivatives are propagated by AD. All computing times were measured on the same machine (a four-core virtual machine on a laptop CPU, without GPU) and exclude the initial compilation of derivatives and the monitoring of convergence.

\subsection{Microkinetic Modeling of CO Oxidation} \label{sec:res_mkm}

\emph{The three optimizers share the same data, objective, variational family, and initial guess} ($\boldsymbol{\mu} = 0.5\cdot{\bf 1}$ and ${\bf s} = -3\cdot{\bf 1}$). Adam-SGD uses $K=3$ fresh samples and one measurement per update, a learning rate of $10^{-3}$, and $1{,}000$ epochs ($29{,}000$ updates). TR-SAA and Adam-SAA use the same nested banks with $K = 8 \rightarrow 32 \rightarrow 128$ samples. TR-SAA uses gradient tolerances of $10^{-3}$ in the intermediate stages and $10^{-4}$ in the final stage, an initial trust-region radius of $0.1$, a maximum radius of $10$, and at most $100$ iterations per stage. Adam-SAA uses full gradients of $F_K$, a learning rate of $10^{-3}$, and $1{,}000$ iterations per stage. All solutions are evaluated on an independent audit bank of $512$ samples.

\subsubsection{VI-PCML: Posterior Densities of Kinetic Parameters} \label{sec:res_vipcml}

\begin{figure}[htbp]
    \centering
    \includegraphics[width=0.99\textwidth]{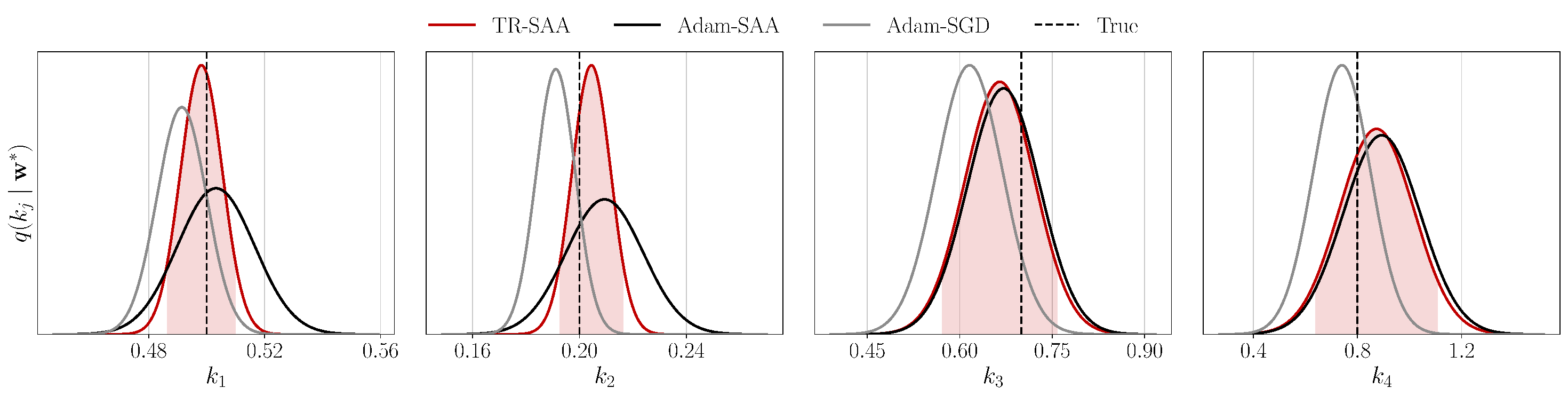}
    \caption{Marginal posterior densities $q(k_j \mid {\bf w}^*)$ of the rate constants for TR-SAA, Adam-SAA, and Adam-SGD. The shaded region is the $90\%$ credible interval of the TR-SAA posterior; dashed lines are the true values.}
    \label{fig:marginals}
\end{figure}

Table \ref{tab:posterior} and Figure \ref{fig:marginals} summarize the variational posteriors of the four rate constants. The TR-SAA posterior is centered close to the true parameters: every posterior mean deviates from the true value by less than one posterior standard deviation ($0.25$ to $0.61$), and every true value lies within its $90\%$ marginal credible interval. More importantly, \emph{the posteriors reveal which parameters are estimated reliably}. The adsorption rate constants $k_1$ and $k_2$ are sharply identified, with coefficients of variation (CV, the ratio of the posterior standard deviation to the posterior mean) of $1.5\%$ and $3.5\%$, whereas the surface reaction and CO$_2$ desorption rate constants $k_3$ and $k_4$ have CVs of $8.6\%$ and $16.5\%$. This ranking is physically meaningful: starting from a clean surface, adsorption dominates the early transients and leaves a strong signature in all coverages, whereas the reaction and desorption steps act on small coverages that are weakly informed by the noisy measurements. VI-PCML thus also indicates which parameters would benefit from additional, targeted experiments.

\begin{table}[htbp]
\centering
\caption{Variational posteriors of the kinetic parameters for the three optimizers: posterior mean $\pm$ standard deviation, and coefficient of variation (CV) in parentheses. The true parameters are $\boldsymbol{\theta}^{\mathrm{true}} = [0.5\;\,0.2\;\,0.7\;\,0.8]^{\top}$. All true values lie within the $90\%$ credible intervals (mean $\pm\,1.645$ standard deviations).}
\label{tab:posterior}
\small
\setlength{\tabcolsep}{5pt}
\renewcommand{\arraystretch}{1.25}
\begin{tabular}{c c c c c}
\hline
\textbf{Parameter} & \textbf{True} & \textbf{TR-SAA} & \textbf{Adam-SAA} & \textbf{Adam-SGD} \\
\hline
$k_1$ & 0.5 & $0.4982 \pm 0.0072$ (1.5\%) & $0.5032 \pm 0.0133$ (2.6\%) & $0.4914 \pm 0.0086$ (1.7\%) \\
$k_2$ & 0.2 & $0.2044 \pm 0.0072$ (3.5\%) & $0.2094 \pm 0.0144$ (6.9\%) & $0.1911 \pm 0.0074$ (3.8\%) \\
$k_3$ & 0.7 & $0.6650 \pm 0.0570$ (8.6\%) & $0.6710 \pm 0.0586$ (8.7\%) & $0.6159 \pm 0.0535$ (8.7\%) \\
$k_4$ & 0.8 & $0.8729 \pm 0.1437$ (16.5\%) & $0.8928 \pm 0.1483$ (16.6\%) & $0.7399 \pm 0.1097$ (14.8\%) \\
\hline
\end{tabular}
\end{table}

The posterior predictive distribution is shown in Figure \ref{fig:node_vs_pcml}c. The predictive mean has a root mean squared error (RMSE) of $0.0041$ with respect to the noise-free trajectories, which is an order of magnitude smaller than the measurement noise. The pointwise $90\%$ predictive bands (from $500$ posterior samples) are narrow (average widths of $0.020$ to $0.032$) and contain the true trajectories at all time points. Because every sample integrates \eqref{eq:mkm}, \emph{the site balance holds exactly for every sample}.

\subsubsection{Unconstrained NODE versus VI-PCML: Information Embedded in Physics} \label{sec:res_node}

We compare VI-PCML against an unconstrained NODE whose vector field is an NN with two hidden layers of 64 neurons (4{,}740 parameters), trained with Adam (learning rate $10^{-3}$) by minimizing the mean squared error between the integrated trajectory and the measurements. We train a single NODE (200 epochs) and an ensemble of 10 NODEs from different random initializations (500 epochs each) \cite{lakshminarayanan2017ensembles}, for which we report the mean and the 5th-95th percentile band of the member predictions. The NODEs are trained on 120 measurements on $t \in [0,10]$, i.e., \emph{about four times more data than VI-PCML}.

\begin{figure}[htbp]
    \centering
    \includegraphics[width=0.99\textwidth]{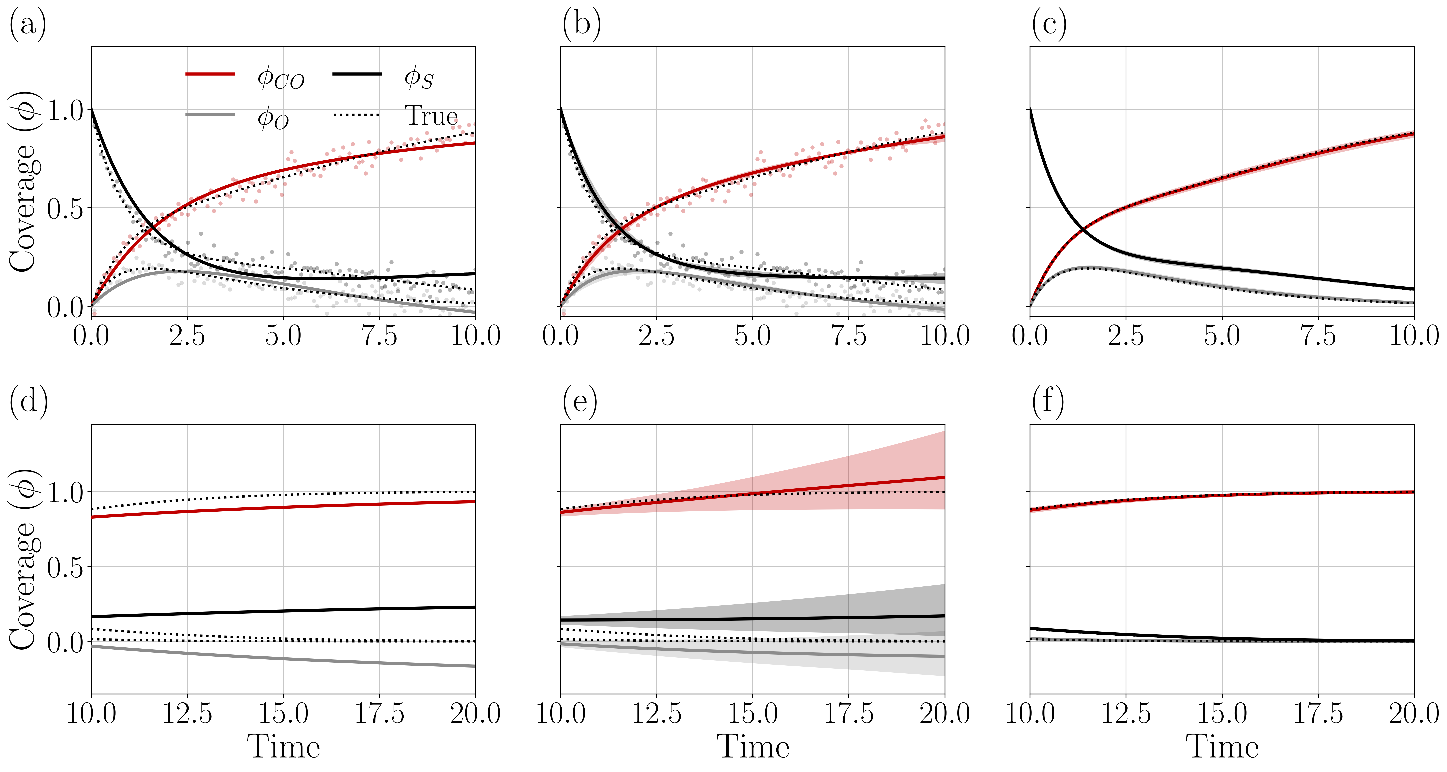}
    \caption{Unconstrained NODEs versus VI-PCML on the training range (top, $t \le 10$) and on the extrapolation (test) range (bottom, $10 < t \le 20$), on which all models are integrated beyond the last measurement without retraining. Columns: (a), (d) single NODE; (b), (e) mean and $90\%$ band of an ensemble of 10 NODEs; (c), (f) VI-PCML predictive mean and $90\%$ band. The NODEs are trained on 120 measurements (markers in (a), (b)) and VI-PCML on 29 (not shown). Red: $\phi_{CO}$; gray: $\phi_O$; black: $\phi_S$; dotted lines are the true trajectories, and the CO$_2$ coverage is omitted.}
    \label{fig:node_vs_pcml}
\end{figure}

The single NODE (Figure \ref{fig:node_vs_pcml}a) reproduces the shape of the trajectories, but it predicts a free-site coverage that levels off near $0.17$ (twice the true value at $t=10$), drives the O coverage to negative values (minimum of $-0.031$), and violates the site balance by up to $0.025$. The ensemble mean (Figure \ref{fig:node_vs_pcml}b) also deviates systematically from the true trajectories at later times; its members reach negative O coverages (minimum of $-0.042$) and violate the site balance by up to $0.079$. \emph{Nothing in the structure of these models enforces nonnegative coverages or the conservation of surface sites.}

The ensemble is also overconfident. Its band is as wide as that of VI-PCML (average widths of $0.026$ versus $0.032$ for $\phi_{CO}$ and $0.033$ versus $0.021$ for $\phi_S$), but it contains the true trajectory at only $19\%$, $48\%$, and $12\%$ of the time points for $\phi_{CO}$, $\phi_O$, and $\phi_S$. In contrast, the VI-PCML bands contain the true trajectories at all time points, and the VI-PCML predictive mean is about five times more accurate (RMSE of $0.0041$ versus $0.020$), even though the NODEs were trained on four times more data. \emph{The comparison quantifies the information that is embedded in the physics}: the stoichiometric structure reduces the hypothesis space from an NN with thousands of parameters to four rate constants, and this information would otherwise have to be extracted from considerably more data. We note that the two uncertainty characterizations differ in nature: the ensemble spread reflects the variability of training across random initializations, whereas the VI-PCML bands derive from an approximation of the posterior of physically interpretable parameters.

The differences are larger outside the training range (Figures \ref{fig:node_vs_pcml}d-f), where all models are integrated to $t=20$ without retraining. The error of the single NODE grows from $0.031$ to $0.114$, and its O coverage reaches $-0.17$. The ensemble band widens (average widths of $0.13$ to $0.25$) and contains the true $\phi_{CO}$ and $\phi_O$ at most time points, but it extends to negative coverages and to coverages above one, it never contains the true free-site coverage, and its members violate the site balance by up to $0.86$. \emph{The VI-PCML band instead narrows outside the training range} (average widths of $0.004$ to $0.019$), contains the true trajectories at all time points, and its mean has an RMSE of $0.0025$ (versus $0.079$ for the ensemble mean). This occurs because every sampled parameter vector yields a trajectory that satisfies the site balance and approaches the same steady state, so that the parametric uncertainty has a vanishing effect on the predictions; the unconstrained NODEs have no such structure, and their predictions drift apart once the data no longer constrain them.

The unconstrained NODE and the MKM are the limiting cases of \eqref{eq:hybrid}. When the mechanism is incomplete, an NN correction ${\bf f}_{ML}$ embedded within the stoichiometric structure retains the conservation of surface sites while gaining flexibility, and VI-PCML provides a consistent approach to compare such blending strategies: \emph{a structure that embeds more (correct) physics should yield a narrower posterior for the same data, whereas a systematic misfit can signal missing physics}.

\subsubsection{First-Order versus Second-Order VI-PCML} \label{sec:res_optim}

\begin{figure}[htbp]
    \centering
    \includegraphics[width=0.99\textwidth]{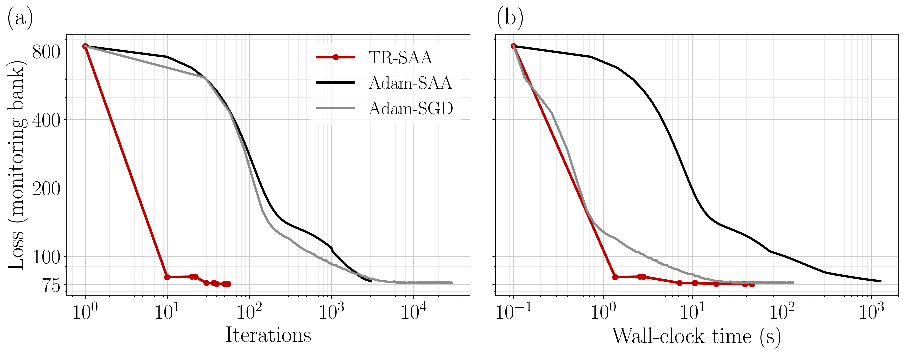}
    \caption{Convergence of first-order (Adam-SGD and Adam-SAA) and second-order (TR-SAA) VI for the same data and initialization. The reverse KL objective, evaluated on a monitoring bank, is shown against (a) the number of iterations and (b) the wall-clock time. For Adam-SGD, an iteration is one stochastic update.}
    \label{fig:convergence}
\end{figure}

Figure \ref{fig:convergence} shows the convergence of the three optimizers, and Table \ref{tab:optim} summarizes their computational performance. \emph{TR-SAA met the gradient tolerance in all three stages, with a total of 55 iterations} (57 objective-gradient and 57 Gauss-Newton matrix evaluations) and 46.1 s. Adam-SAA exhausted its budget of $3{,}000$ iterations in 1,257.3 s without meeting a stationarity criterion, and Adam-SGD performed $29{,}000$ stochastic updates in 132.2 s. The objective of TR-SAA drops sharply within the first few iterations, whereas both Adam variants decrease it slowly.

Table \ref{tab:breakdown} shows where the computing time is spent. For the two SAA methods, essentially all the time is spent in the evaluation of the model and its derivatives, and the linear algebra of the optimizer (including the trust-region subproblem, which involves only 8 variables) is negligible. In TR-SAA, the Gauss-Newton matrix accounts for 52\% of the time; for the largest bank, one evaluation of this matrix costs about 1.1 times one evaluation of the objective and its gradient, which in turn costs about 18 times one evaluation of the objective alone (i.e., the forward solution of the model for all samples). \emph{Derivatives, and not forward solves, therefore dominate the cost}, and 77\% of the time is spent in the last stage, in which the bank is the largest and the iterate is already close to the solution. For Adam-SGD, each update involves a single measurement and three samples and is so inexpensive that 39\% of the time is overhead of the implementation (the update loop is not compiled); its inexpensive updates also explain its fast initial progress in wall-clock time (Figure \ref{fig:convergence}b).

\begin{table}[htbp]
\centering
\caption{Computational performance of first-order and second-order VI-PCML. The audit objective is the reverse KL objective \eqref{eq:LK} evaluated at the final solution on a common bank of 512 samples (mean $\pm$ Monte Carlo standard error). Computing times exclude monitoring and the initial compilation of derivatives.}
\label{tab:optim}
\small
\setlength{\tabcolsep}{5pt}
\renewcommand{\arraystretch}{1.25}
\begin{tabularx}{\textwidth}{@{}
>{\raggedright\arraybackslash}p{3.6cm}
>{\centering\arraybackslash}X
>{\centering\arraybackslash}X
>{\centering\arraybackslash}X
@{}}
\hline
 & \textbf{Adam-SGD} (first order) & \textbf{Adam-SAA} (first order) & \textbf{TR-SAA} (second order) \\
\hline
Samples per evaluation & $K = 3$ (fresh) & $K = 8 \rightarrow 32 \rightarrow 128$ & $K = 8 \rightarrow 32 \rightarrow 128$ \\
Data per update & one measurement & all measurements & all measurements \\
Iterations & $29{,}000$ & $3{,}000$ (budget) & 55 \\
Termination & iteration budget & iteration budget & converged ($10^{-4}$) \\
Computing time (s) & 132.2 & 1,257.3 & 46.1 \\
Audit objective & $76.07 \pm 0.10$ & $77.23 \pm 0.25$ & $75.42 \pm 0.08$ \\
\hline
\end{tabularx}
\end{table}

\begin{table}[htbp]
\centering
\caption{Share of the computing time spent in each step of the algorithms for the MKM (Algorithms \ref{alg:adam_sgd} and \ref{alg:tr_saa}). The shares of the SAA methods were measured with timers in the run of Table \ref{tab:optim}, and those of Adam-SGD in a separate run with a timer around each objective-gradient evaluation (script \texttt{supplementary\_checks.py} of the code repository); they exclude compilation and monitoring. Sampling and reparameterization are included in the objective and gradient evaluation and take a negligible fraction of its time.}
\label{tab:breakdown}
\small
\setlength{\tabcolsep}{6pt}
\renewcommand{\arraystretch}{1.25}
\begin{tabular}{>{\raggedright\arraybackslash}p{7.4cm} c c c}
\hline
\textbf{Step} & \textbf{Adam-SGD} & \textbf{Adam-SAA} & \textbf{TR-SAA} \\
\hline
Objective and gradient (forward solve and reverse-mode AD) & 61\% & $>99.9\%$ & 48\% \\
Gauss-Newton matrix (residual Jacobians) & -- & -- & 52\% \\
Step computation (Adam update or trust-region subproblem) and overhead & 39\% & $<0.1\%$ & 0.1\% \\
\hline
\multicolumn{4}{>{\raggedright\arraybackslash}p{12.6cm}}{\textit{TR-SAA by stage (iterations; share of time)}: $K=8$ (22; 6\%), $K=32$ (15; 17\%), $K=128$ (18; 77\%)} \\
\hline
\end{tabular}
\end{table}

The audit objective (Table \ref{tab:optim}) compares the quality of the solutions on samples that were not used by any optimizer. TR-SAA attains the lowest value: the paired differences with respect to Adam-SAA and Adam-SGD are $1.82 \pm 0.18$ and $0.66 \pm 0.04$ (mean $\pm$ paired Monte Carlo standard error). \emph{TR-SAA thus reaches a better solution than Adam-SAA in about $27$ times less computing time and $55$ times fewer iterations.} TR-SAA also required $2.9$ times less computing time than Adam-SGD ($46.1$ versus $132.2$ s for the complete runs). This advantage, however, depends on the implementation and the hardware. The robust advantages of TR-SAA over Adam-SGD are the lower final objective, the stationarity certificate, and the reproducibility of the solution for a given sample bank.

\emph{These differences translate into differences in the posteriors} (Table \ref{tab:posterior} and Figure \ref{fig:marginals}). Adam-SAA overestimates the posterior standard deviations of $k_1$ and $k_2$ by factors of $1.8$ and $2.0$ relative to TR-SAA, because the fixed learning rate limits the rate at which the log standard deviations decrease from their initial values; its predictive bands are thus wider (average widths of $0.021$ to $0.056$). Adam-SGD attains standard deviations comparable to those of TR-SAA, but its posterior means are shifted by the noise of the stochastic gradients (e.g., $k_3 = 0.6159$, which is $1.57$ posterior standard deviations from the true value), and its predictive bands miss the true CO$_2$ trajectory at $8\%$ of the time points. The RMSE of the predictive mean is $0.0041$ for TR-SAA, $0.0045$ for Adam-SAA, and $0.0053$ for Adam-SGD.

A TR-SAA iteration is more expensive than an Adam iteration, because it requires the residual Jacobians of all samples and the solution of the trust-region subproblem. However, the Gauss-Newton curvature yields well-scaled steps in both the means and the log standard deviations, so that \emph{TR-SAA converges in orders-of-magnitude fewer iterations and in less total time, and the deterministic SAA objective provides a verifiable stationarity criterion}. The nested banks keep the early iterations inexpensive: most of the decrease of the objective is obtained with the smallest bank. First-order methods remain attractive when the number of parameters is very large, because their cost per iteration and memory scale linearly with the number of parameters; in such settings, the second-order approach can be retained through Hessian-free Gauss-Newton products \cite{steihaug1983, martens2010hessianfree} and parallel computing \cite{zavala2008parallel}. The SAA solution depends on the sample bank and, for small banks, can underestimate the posterior variance \cite{giordano2024dadvi, zimmermann2024visa}; the sequential strategy and the independent audit bank mitigate and check this issue.

\subsection{CSTR with Unknown Kinetics} \label{sec:res_cstr}

All CSTR models were solved with TR-SAA with the same banks, tolerances, and trust-region settings as for the MKM, and at most 200 iterations per stage (300 for the variant with VI over the NN parameters). The PCML model converged in all three stages in 200 iterations (141, 24, and 35) and 11.7 s; most iterations are spent in the first stage, in which the NN learns the kinetics. The mechanistic model required 57 iterations and 3.2 s. The audit objective of the mechanistic model ($262.8$) is more than three times that of the PCML model ($79.3$), which is close to that of a reference model with the true rate constant ($80.5$); that is, \emph{the Arrhenius law cannot explain the training data, whereas the PCML model explains them to within the measurement noise}.

\begin{figure}[htbp]
    \centering
    \includegraphics[width=0.99\textwidth]{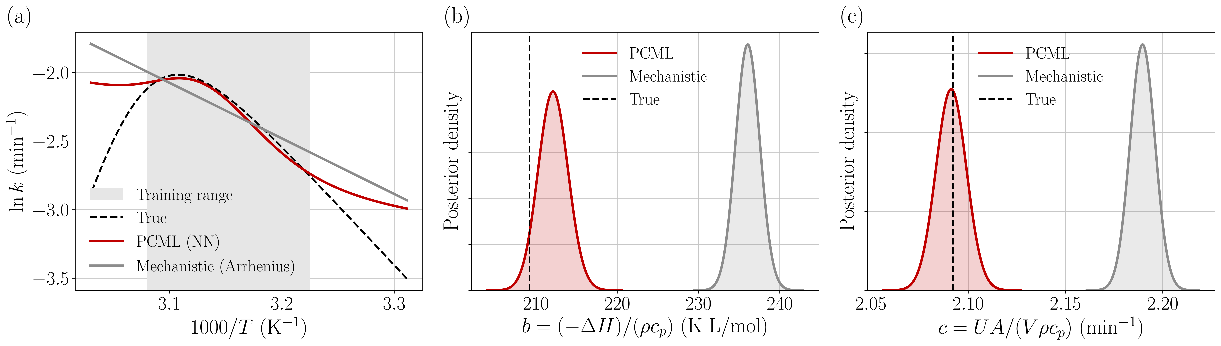}
    \caption{CSTR: learned closure and parametric uncertainty. (a) Logarithm of the rate constant against the inverse temperature: true kinetics, NN closure of the PCML model, and Arrhenius law of the mechanistic model; the shaded region is the temperature range of the training data. (b), (c) Posteriors of the energy-balance parameters for the PCML and mechanistic models; dashed lines are the true values.}
    \label{fig:cstr_par}
\end{figure}

Table \ref{tab:cstr_post} and Figures \ref{fig:cstr_par}b-c summarize the posteriors of the energy-balance parameters. The PCML model recovers both parameters: the posterior medians deviate from the true values by +1.4\% ($b$) and -0.04\% ($c$), both $90\%$ credible intervals contain the true values, and the posteriors are close to those of the reference model. The mechanistic model, in contrast, yields $b$ and $c$ biased by +12.8\% and +4.7\%, with posteriors that are even narrower than those of the PCML model and that exclude the true values: the Arrhenius law compensates for the loss of activity at high temperature with a smaller activation temperature ($E \approx 4{,}059$ K instead of $8{,}750$ K; Figure \ref{fig:cstr_par}a) and an inflated heat of reaction. In other words, \emph{an incorrect closure does not only degrade the fit but also corrupts the first-principles parameters, and the resulting posterior is confidently wrong}. The PCML model removes this bias because the NN absorbs the unknown temperature dependence, while the balances keep $b$ and $c$ identifiable. The learned rate constant (Figure \ref{fig:cstr_par}a) follows the true one within the temperature range of the training data, including the maximum caused by deactivation, and levels off outside of it, where the data contain no information.

\begin{table}[htbp]
\centering
\caption{CSTR case study: variational posteriors of the energy-balance parameters $b = (-\Delta H)/(\rho c_p)$ (K L/mol) and $c = UA/(V\rho c_p)$ (min$^{-1}$): posterior median $\pm$ half-width of the $90\%$ credible interval (i.e., the interval is the median $\pm$ the reported value), and coefficient of variation (CV). The true values are $b = 209.2$ and $c = 2.092$. The reference model uses the true rate constant, which is unknown in practice.}
\label{tab:cstr_post}
\small
\setlength{\tabcolsep}{5pt}
\renewcommand{\arraystretch}{1.25}
\begin{tabular}{l c c c c}
\hline
\textbf{Model} & \textbf{$b$} & \textbf{CV} & \textbf{$c$} & \textbf{CV} \\
\hline
PCML (VI on $\boldsymbol{\theta}_P$) & $212.1 \pm 3.0$ & 0.87\% & $2.091 \pm 0.013$ & 0.37\% \\
PCML (VI on $\boldsymbol{\theta}_P$ and NN) & $210.0 \pm 3.0$ & 0.85\% & $2.082 \pm 0.011$ & 0.33\% \\
Mechanistic (Arrhenius) & $236.1 \pm 2.4$ & 0.63\% & $2.190 \pm 0.011$ & 0.29\% \\
Reference (true kinetics) & $211.5 \pm 2.9$ & 0.83\% & $2.103 \pm 0.012$ & 0.34\% \\
\hline
\end{tabular}
\end{table}

\begin{figure}[htbp]
    \centering
    \includegraphics[width=0.9\textwidth]{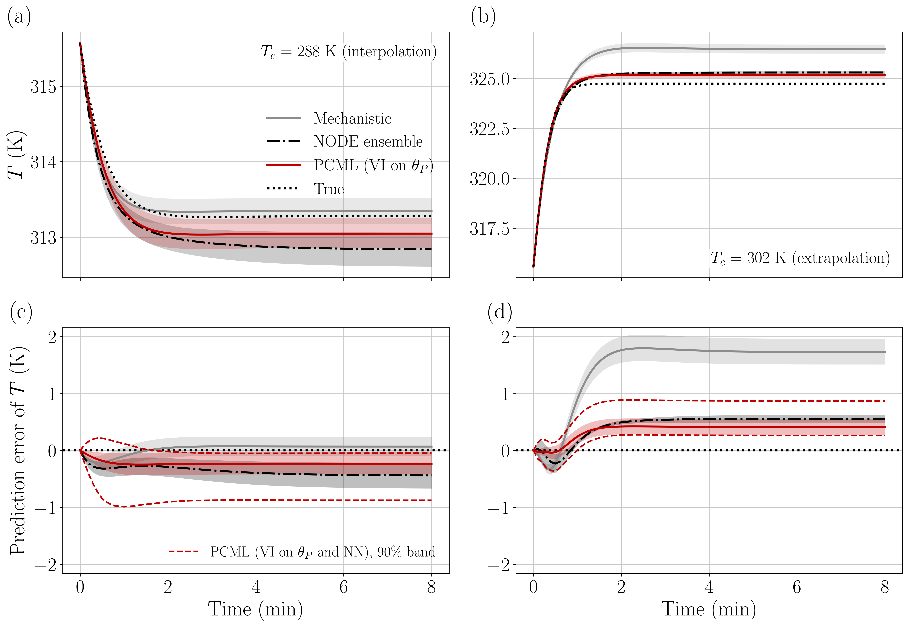}
    \caption{CSTR: predictive uncertainty at two held-out coolant temperatures, (a), (c) interpolation ($T_c = 288$ K) and (b), (d) extrapolation ($T_c = 302$ K). (a), (b) Reactor temperature: predictive means and $90\%$ bands of the mechanistic model, a NODE ensemble, and the PCML model with VI over the physical parameters; the dotted line is the true trajectory. (c), (d) Prediction errors and their $90\%$ bands; a correct band contains the zero line. Dashed lines are the $90\%$ band of the PCML model with VI over the physical and NN parameters.}
    \label{fig:cstr_res}
\end{figure}

Table \ref{tab:cstr_pred} and Figure \ref{fig:cstr_res} compare the predictive distributions at held-out coolant temperatures, which is the quantity of interest for deployment; Figures \ref{fig:cstr_res}c-d show the same predictions as errors with respect to the true trajectory, so that the location and the width of the $90\%$ bands can be compared directly. \emph{The PCML model is the most accurate at interpolated conditions} (temperature RMSE of $0.19$ K, versus $0.28$ K for the NODE ensemble and $0.61$ K for the mechanistic model) and at extrapolated conditions ($0.66$, $0.74$, and $1.36$ K, respectively). The NODE ensemble does not respect the structure of the balances: the relation between the material and energy balances (Section \ref{sec:case_cstr}) is violated by up to 2.4-8.8 K/min, whereas it holds exactly for every sample of the PCML model.

The predictive bands require care (Figures \ref{fig:cstr_res}c-d). With point-estimated NN parameters, the bands of the PCML model reflect only the uncertainty of $b$ and $c$; because these are sharply identified, the bands are narrow (average width of $0.36$ K) and contain the true trajectories at only 2\% (concentration) and 52\% (temperature) of the time points. The bands of the mechanistic model and of the NODE ensemble also fail to contain the true trajectories (Table \ref{tab:cstr_pred}), and they are centered further from them. Extending the variational family to the NN parameters (Section \ref{sec:vi_hybrid}; 54 variables, 266 iterations, 32.0 s) widens the bands (average width of $0.77$ K) and raises the coverage to 37\% and 58\%, at the cost of a less accurate predictive mean (RMSE of $0.41$ K), and its posteriors of $b$ and $c$ remain consistent with the true values. At the interpolated condition of Figure \ref{fig:cstr_res}c, this wider band contains the true trajectory at all times; at the extrapolated condition of Figure \ref{fig:cstr_res}d, no model contains it after the transient, but the PCML bands are the closest to it (error of about $0.4$ K, versus $1.7$ K for the mechanistic model). The formulation with point-estimated NN parameters is therefore well suited for estimating the physical parameters, whereas \emph{predictive UQ away from the data requires that the uncertainty of the ML component is also quantified}, which likely requires richer variational families.

\begin{table}[htbp]
\centering
\caption{CSTR case study: predictions at held-out coolant temperatures. RMSE with respect to the noise-free trajectories, fraction of time points at which the true trajectory lies within the $90\%$ band (coverage), and band width for the temperature. Interpolation: $T_c \in \{284, 288, 292, 297\}$ K; extrapolation: $T_c \in \{280, 302\}$ K.}
\label{tab:cstr_pred}
\small
\setlength{\tabcolsep}{3pt}
\renewcommand{\arraystretch}{1.25}
\begin{tabular}{l c c c c c c c}
\hline
 & \multicolumn{5}{c}{\textbf{Interpolation}} & \multicolumn{2}{c}{\textbf{Extrapolation}} \\
 & RMSE $C_A$ & RMSE $T$ & Coverage $C_A$ & Coverage $T$ & Width $T$ & RMSE $C_A$ & RMSE $T$ \\
 & (mol/L) & (K) & & & (K) & (mol/L) & (K) \\
\hline
PCML (VI on $\boldsymbol{\theta}_P$) & $0.0030$ & $0.19$ & 2\% & 52\% & $0.36$ & $0.0082$ & $0.66$ \\
PCML (VI on $\boldsymbol{\theta}_P$ and NN) & $0.0057$ & $0.41$ & 37\% & 58\% & $0.77$ & $0.0143$ & $1.14$ \\
Mechanistic (Arrhenius) & $0.0098$ & $0.61$ & 5\% & 24\% & $0.33$ & $0.0180$ & $1.36$ \\
NODE ensemble & $0.0042$ & $0.28$ & 20\% & 20\% & $0.27$ & $0.0090$ & $0.74$ \\
\hline
\end{tabular}
\end{table}

\subsection{Membrane Filtration with Fouling} \label{sec:res_membrane}

Recall that the PCML membrane model consists of the mechanistic flux law, solute-passage law, and balances \eqref{eq:mem_flux}-\eqref{eq:mem_bal}, in which the unknown specific fouling resistance is computed by an NN \eqref{eq:mem_nn}; VI is applied to the three membrane parameters, and the 49 NN parameters are point estimates. The PCML model (55 variables) converged in all three stages in 367 TR-SAA iterations (145, 29, and 193) and 763 s, and the mechanistic model in 58 iterations and 7.5 s. \emph{The mechanistic (constant-$\alpha$) model cannot represent both the fast initial flux decline caused by pore blocking and the slower decline that follows}: its flux residuals on the training data have a root mean square of $1.68$ LMH (it underpredicts the initial flux by $5$ LMH on average), versus $0.98$ LMH for the PCML model and a noise level of $1$ LMH. Accordingly, the audit objective of the mechanistic model ($421.5$) is almost twice that of the PCML model ($219.9$), which is close to that of a reference model with the true fouling law ($221.5$).

\begin{figure}[htbp]
    \centering
    \includegraphics[width=0.99\textwidth]{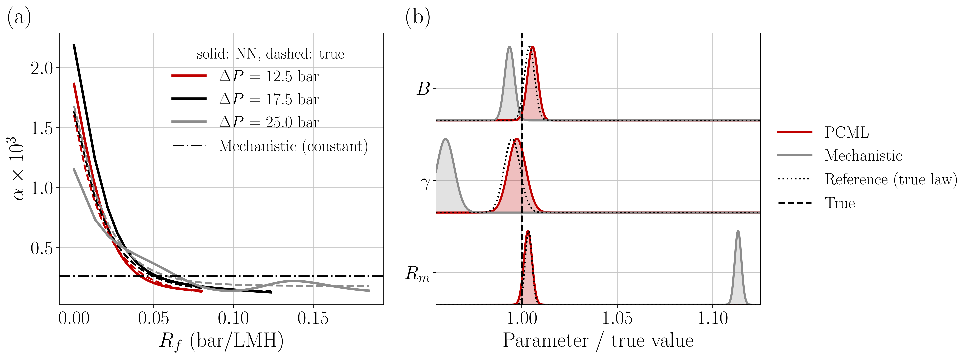}
    \caption{Membrane: learned closure and parametric uncertainty. (a) Specific fouling resistance along the true trajectories of the three held-out runs: true values (dashed), NN closure of the PCML model (solid), and constant value of the mechanistic model. (b) Posteriors of the membrane parameters, scaled by their true values, for the PCML, mechanistic, and reference models.}
    \label{fig:mem_par}
\end{figure}

Table \ref{tab:mem_post} and Figure \ref{fig:mem_par}b summarize the posteriors of the membrane parameters. The PCML model recovers $R_m$ and $\gamma$ to within 0.33\% and 0.25\% of their true values, with $90\%$ credible intervals that contain them. Its estimate of $B$ deviates by +0.6\% and its interval narrowly misses the true value; however, the reference model with the true fouling law yields a similar estimate (+0.4\%), and its interval for $R_m$ also narrowly excludes the true value. Such deviations are therefore caused by the noise realization, not by the NN closure, and \emph{the PCML posterior closely follows that of the reference model for all three parameters}. The mechanistic model, in contrast, yields biased estimates of $R_m$ (+11.3\%) and $\gamma$ (-4.0\%) with narrow posteriors that exclude the true values: because a constant $\alpha$ underestimates the fast initial fouling, the model attributes part of the early flux decline to a larger clean-membrane resistance. The learned specific fouling resistance (Figure \ref{fig:mem_par}a) follows the true one along the trajectories of the held-out runs, including its decrease as the pores are blocked and its dependence on the pressure, whereas the mechanistic model can only represent an average value ($0.26 \times 10^{-3}$).

\begin{table}[htbp]
\centering
\caption{Membrane case study: variational posteriors of the membrane resistance $R_m$ (bar/LMH), the osmotic coefficient $\gamma$ (bar L/g), and the solute permeance $B$ (LMH): posterior median $\pm$ half-width of the $90\%$ credible interval. The coefficients of variation of the PCML model are 0.21\%, 0.47\%, and 0.27\%. The reference model uses the true fouling law, which is unknown in practice.}
\label{tab:mem_post}
\small
\setlength{\tabcolsep}{5pt}
\renewcommand{\arraystretch}{1.25}
\begin{tabular}{l c c c}
\hline
\textbf{Model} & \textbf{$R_m$} & \textbf{$\gamma$} & \textbf{$B$} \\
\hline
True & 0.20 & 0.75 & 1.2 \\
PCML (VI on $\boldsymbol{\theta}_P$) & $0.2007 \pm 0.0007$ & $0.7481 \pm 0.0057$ & $1.2068 \pm 0.0053$ \\
Mechanistic (constant $\alpha$) & $0.2227 \pm 0.0006$ & $0.7201 \pm 0.0057$ & $1.1923 \pm 0.0050$ \\
Reference (true fouling law) & $0.2007 \pm 0.0006$ & $0.7462 \pm 0.0052$ & $1.2049 \pm 0.0053$ \\
\hline
\end{tabular}
\end{table}

\begin{figure}[htbp]
    \centering
    \includegraphics[width=0.99\textwidth]{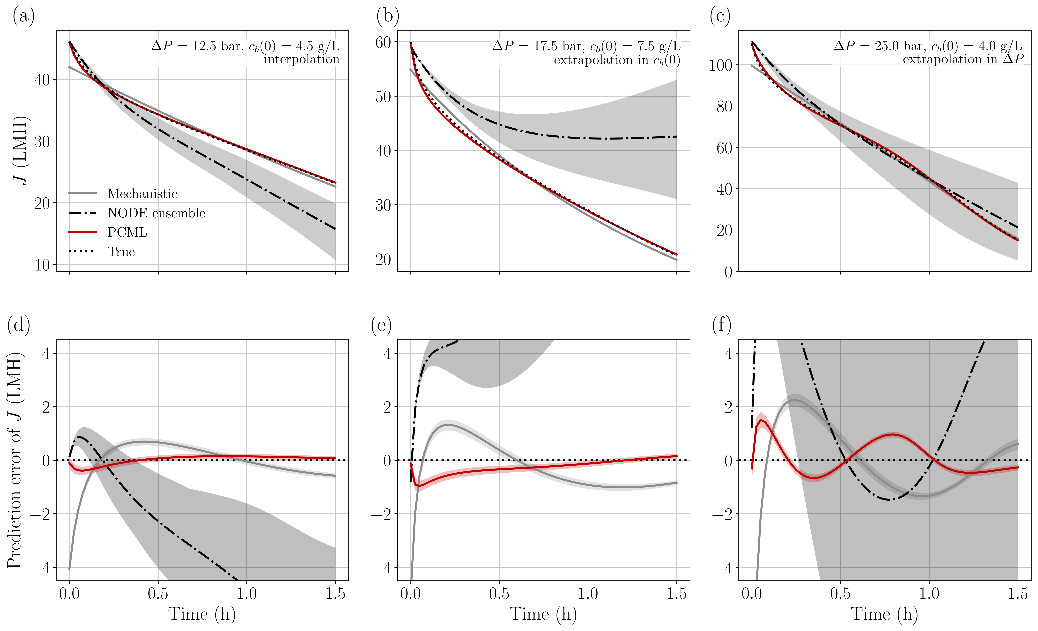}
    \caption{Membrane: predictive uncertainty at the three held-out runs (interpolation, extrapolation in feed concentration, and extrapolation in pressure). (a)-(c) Permeate flux: predictive means and $90\%$ bands of the mechanistic model, a NODE ensemble, and the PCML model; the dotted line is the true trajectory. (d)-(f) Prediction errors and their $90\%$ bands; a correct band contains the zero line.}
    \label{fig:mem_res}
\end{figure}

Table \ref{tab:mem_pred} and Figure \ref{fig:mem_res} compare the predictive distributions at the held-out runs; Figures \ref{fig:mem_res}d-f show the prediction errors and their $90\%$ bands. \emph{The PCML model is the most accurate in all three runs}, with flux RMSEs of $0.16$, $0.38$, and $0.62$ LMH, compared with $0.82$, $1.09$, and $1.90$ LMH for the mechanistic model. The NODE ensemble generalizes poorly to new operating conditions (flux RMSEs of $4.2$, $12.0$, and $3.8$ LMH), and its members disagree strongly (average band widths of $5$-$22$ LMH); nevertheless, in run B its band contains the true flux at 0\% of the time points. Moreover, 20\% of its predicted trajectories show a flux that increases in time and 10\% predict negative permeate concentrations, both of which are physically impossible; neither occurs for any sample of the PCML model. As in the CSTR case, the bands of the PCML model reflect only the uncertainty of the membrane parameters and are therefore narrow (coverages of the true flux of 34\%, 25\%, and 11\%): the remaining error, which is below about $1$ LMH except during the first minutes of the run at the extrapolated pressure, is the error of the NN closure, which this band does not account for.

\begin{table}[htbp]
\centering
\caption{Membrane case study: predictions at held-out runs. RMSE of the predictive mean of the permeate flux $J$ (LMH) and of the permeate concentration $c_p$ (g/L) with respect to the noise-free trajectories, and fractions of predicted trajectories (posterior samples or ensemble members, over all three runs) in which the flux increases at some time or the permeate concentration becomes negative, both of which are physically impossible.}
\label{tab:mem_pred}
\small
\setlength{\tabcolsep}{4pt}
\renewcommand{\arraystretch}{1.25}
\begin{tabular}{l c c c c c c c c}
\hline
 & \multicolumn{2}{c}{\textbf{Run A}} & \multicolumn{2}{c}{\textbf{Run B}} & \multicolumn{2}{c}{\textbf{Run C}} & \textbf{Rising} & \textbf{Negative} \\
 & RMSE $J$ & RMSE $c_p$ & RMSE $J$ & RMSE $c_p$ & RMSE $J$ & RMSE $c_p$ & \textbf{flux} & \textbf{$c_p$} \\
\hline
PCML (VI on $\boldsymbol{\theta}_P$) & $0.16$ & $0.001$ & $0.38$ & $0.003$ & $0.62$ & $0.021$ & 0\% & 0\% \\
Mechanistic (constant $\alpha$) & $0.82$ & $0.004$ & $1.09$ & $0.012$ & $1.90$ & $0.022$ & 0\% & 0\% \\
NODE ensemble & $4.19$ & $0.084$ & $12.01$ & $0.379$ & $3.82$ & $0.239$ & 20\% & 10\% \\
\hline
\end{tabular}
\end{table}

In summary, the PCML model improves on the mechanistic model in the three aspects that matter for the use of the model, and the comparison is direct because both models share the same physics and differ only in the fouling law. (i) \emph{Fit}: the audit objective of the PCML model is essentially that of the reference model with the true fouling law, whereas that of the mechanistic model is almost twice as large. (ii) \emph{Parameters}: the PCML model recovers the membrane parameters to within $0.6\%$, whereas the mechanistic model overestimates $R_m$ by $11.3\%$ and underestimates $\gamma$ by $4.0\%$. Importantly, the posteriors of the mechanistic model are as narrow as those of the PCML model; the mechanistic model is confidently wrong, and its uncertainty estimates give no warning that the fouling law is misspecified. (iii) \emph{Predictions}: at the held-out runs, the flux RMSE of the PCML model is lower by factors of $5.1$, $2.9$, and $3.1$, and the RMSEs of the permeate concentration are lower by factors of about 4 in runs A and B and are similar in run C. These gains come at a computational price ($763$ s versus $7.5$ s) and require data that are informative about the unknown relation. The mechanistic model nevertheless remains far better than the unconstrained NODE ensemble: \emph{most of the predictive capability comes from the embedded physics, and the NN closure corrects the part of the physics that is wrong}.

\subsection{Vapor-Liquid Equilibrium of a Non-ideal Mixture} \label{sec:res_vle}

The PCML model with VI over the Antoine constants converged in 191 TR-SAA iterations (156, 10, and 25) and 46.3 s, and the model with VI over all parameters in 282 iterations and 213.0 s; the Margules and Raoult models required 45 and 49 iterations and less than two seconds. The audit objective of the PCML model ($51.8$) matches that of the reference model with the true activity coefficients ($51.3$), whereas those of the Margules model ($2{,}085$) and of Raoult's law ($28{,}477$) are 40 and 550 times larger: \emph{the physics of these two models cannot explain the data}.

\begin{figure}[htbp]
    \centering
    \includegraphics[width=0.99\textwidth]{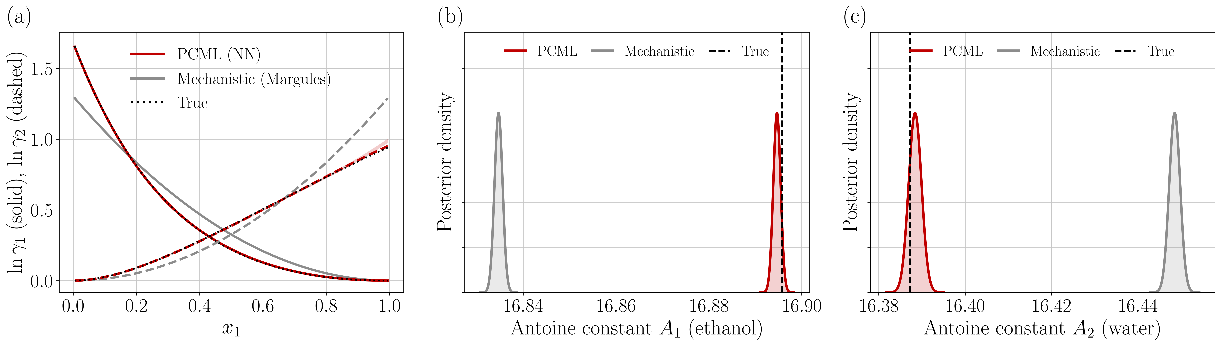}
    \caption{VLE: learned closure and parametric uncertainty. (a) Activity coefficients at 78 $^{\circ}$C: true (NRTL) values, NN closure of the PCML model (with its $90\%$ band), and Margules model. (b), (c) Posteriors of the Antoine constants for the PCML and Margules models; dashed lines are the true values.}
    \label{fig:vle_par}
\end{figure}

Table \ref{tab:vle_post} and Figure \ref{fig:vle_par} summarize the learned activity coefficients and the posteriors of the Antoine constants. The NN closure reproduces the true activity coefficients over the whole composition range (Figure \ref{fig:vle_par}a), including the asymmetry that the Margules model cannot represent, and the PCML model recovers both Antoine constants, with $90\%$ credible intervals that contain the true values; with VI over the NN parameters, the interval of $A_1$ narrowly misses the true value (by $0.002$). The Margules model and Raoult's law yield posteriors that are as narrow as those of the PCML model but that are displaced from the true values by about 50 to 330 posterior standard deviations: the error of the activity model is absorbed by the vapor pressures. As in the CSTR and membrane case studies, \emph{wrong physics do not widen the posterior; they bias it}.

\begin{figure}[htbp]
    \centering
    \includegraphics[width=0.99\textwidth]{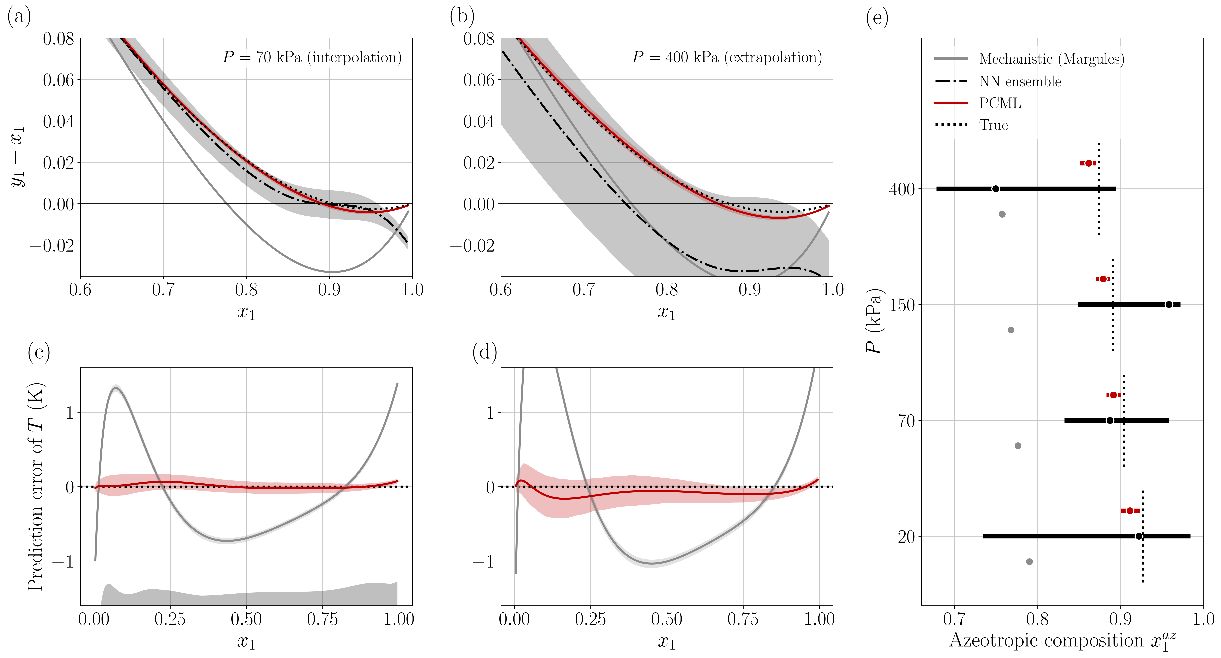}
    \caption{VLE: predictive uncertainty at held-out pressures. (a), (b) Vapor composition relative to the diagonal, $y_1 - x_1$, at an interpolated and an extrapolated pressure (the azeotrope is the zero crossing): predictive means and $90\%$ bands of the Margules model, an NN ensemble, and the PCML model with VI over the physical and NN parameters; the dotted line is the true curve. (c), (d) Prediction errors of the bubble-point temperature and their $90\%$ bands. (e) Azeotropic composition at the four held-out pressures: medians and $90\%$ intervals; dotted lines are the true values.}
    \label{fig:vle_res}
\end{figure}

Table \ref{tab:vle_pred} and Figure \ref{fig:vle_res} compare the predictive distributions at the held-out pressures. The PCML model predicts the bubble-point temperature to within $0.03$ K at the interpolated pressures and to within $0.09$ K at the extrapolated pressures, which is below the measurement noise; the errors of the Margules model ($0.5$ to $1.0$ K) and of Raoult's law ($1.8$ to $2.7$ K) are one to two orders of magnitude larger, and their bands contain the true temperature at about $3\%$ and $1\%$ of the compositions. The NN ensemble fits the training data but, with data at only three pressures, it cannot interpolate or extrapolate in pressure (errors of $1.9$ to $13.5$ K), and its bands, although wide, do not contain the true temperature. \emph{In this case study the predictive bands of the PCML model are informative}: with VI over the physical and NN parameters, the $90\%$ bands contain the true temperature at $96\%$ and $97\%$ of the compositions at the interpolated pressures and at $94\%$ and $78\%$ at the extrapolated pressures (Figures \ref{fig:vle_res}c-d), and they widen away from the training pressures (average widths of $0.17$ K at $70$ kPa and $0.32$ K at $400$ kPa). With point-estimated NN parameters the bands are narrower ($0.06$ to $0.09$ K) and the coverage is lower and less uniform ($25\%$ to $98\%$).

\begin{table}[htbp]
\centering
\caption{VLE case study: variational posteriors of the Antoine constants (posterior mean $\pm$ half-width of the $90\%$ credible interval) and audit objective. The true values are $A_1 = 16.8958$ and $A_2 = 16.3872$. The reference model uses the true activity coefficients, which are unknown in practice.}
\label{tab:vle_post}
\small
\setlength{\tabcolsep}{5pt}
\renewcommand{\arraystretch}{1.25}
\begin{tabular}{l c c c}
\hline
\textbf{Model} & \textbf{$A_1$} & \textbf{$A_2$} & \textbf{Audit objective} \\
\hline
PCML (VI on $\boldsymbol{\theta}_P$) & $16.8947 \pm 0.0013$ & $16.3884 \pm 0.0025$ & $51.8$ \\
PCML (VI on $\boldsymbol{\theta}_P$ and NN) & $16.8924 \pm 0.0014$ & $16.3888 \pm 0.0021$ & $147.2$ \\
Mechanistic (Margules) & $16.8347 \pm 0.0014$ & $16.4486 \pm 0.0021$ & $2{,}085$ \\
Raoult's law & $17.0479 \pm 0.0014$ & $16.7864 \pm 0.0020$ & $28{,}477$ \\
Reference (true activity model) & $16.8958 \pm 0.0013$ & $16.3868 \pm 0.0025$ & $51.3$ \\
\hline
\end{tabular}
\end{table}

The azeotropic composition is a demanding test, because it is determined by a small difference between $y_1$ and $x_1$ in a region in which the equilibrium curve is nearly parallel to the diagonal (Figures \ref{fig:vle_res}a-b). With VI over the physical and NN parameters, the PCML model locates the azeotrope within $0.012$ to $0.016$ of the true mole fraction at all four pressures and captures its shift with pressure, but \emph{its $90\%$ intervals (half-widths of about $0.01$) are systematically below the true values and narrowly miss them} (Figure \ref{fig:vle_res}e). With point-estimated NN parameters, the medians are closer to the true values at all four pressures (errors of $0.001$ to $0.008$), but the intervals are about four times narrower and contain the true value only at $20$ kPa. The reference model contains the true values at all four pressures.

To check whether these findings depend on the realization of the measurement noise, we repeated the VLE study for five additional noise realizations (with the same models, banks, and settings; in one realization, the first stage of the variant with VI over the NN parameters reached its iteration limit, and the subsequent stages converged). Across the six realizations, the $90\%$ intervals of the azeotropic composition contained the true value in 10 of 24 cases (four pressures per realization) with VI over the NN parameters, with a consistent negative bias (mean error of $-0.011$), and in 4 of 24 cases with point-estimated NN parameters, whose medians scatter more around the true values (errors up to $0.032$; in one realization, no azeotrope was predicted at one pressure). The temperature bands contained the true temperature at $89\%$ of the compositions on average with VI over the NN parameters and at $47\%$ with point-estimated NN parameters. Notably, even the reference model with the true activity coefficients is overconfident: its intervals contained the true azeotropic composition in 12 of 24 cases and the true $A_1$ in 3 of 6 realizations (versus 2 of 6 and 0 of 6 for the PCML variants). The two Antoine constants are correlated in the posterior (correlation of $-0.57$ in a Laplace approximation of the reference model, computed with the script \texttt{supplementary\_checks.py} of the code repository), and the mean-field family, which neglects this correlation, underestimates the marginal standard deviation of $A_1$ by about $20\%$. \emph{The mean-field Gaussian family therefore underestimates the uncertainty of the physical parameters and of sensitive derived quantities such as the azeotrope}, and this deficiency is compounded by the error of the NN closure. The alternatives are not usable for design: the Margules model places the azeotrope at $0.76$ to $0.79$ (errors of $0.12$ to $0.14$) with intervals of width of about $0.0025$, Raoult's law predicts no azeotrope, and the intervals of the NN ensemble span $0.12$ to $0.25$.

\begin{table}[htbp]
\centering
\caption{VLE case study: predictions at held-out pressures. RMSE of the bubble-point temperature with respect to the noise-free values, fraction of compositions at which the true temperature lies within the $90\%$ band (coverage), and median and $90\%$ interval of the azeotropic composition $x_1^{az}$ at $400$ kPa (true value: $0.874$).}
\label{tab:vle_pred}
\small
\setlength{\tabcolsep}{4pt}
\renewcommand{\arraystretch}{1.25}
\begin{tabular}{l c c c c c c c c c}
\hline
 & \multicolumn{4}{c}{\textbf{RMSE $T$ (K)}} & \multicolumn{4}{c}{\textbf{Coverage $T$}} & \textbf{$x_1^{az}$ at 400 kPa} \\
$P$ (kPa) & 20 & 70 & 150 & 400 & 20 & 70 & 150 & 400 & \\
\hline
PCML (VI on $\boldsymbol{\theta}_P$) & $0.05$ & $0.02$ & $0.02$ & $0.04$ & 25\% & 86\% & 98\% & 75\% & $0.871$ $[0.869, 0.874]$ \\
PCML (VI on $\boldsymbol{\theta}_P$ and NN) & $0.04$ & $0.03$ & $0.03$ & $0.09$ & 94\% & 96\% & 97\% & 78\% & $0.862$ $[0.851, 0.870]$ \\
Mechanistic (Margules) & $0.48$ & $0.64$ & $0.79$ & $1.04$ & 4\% & 3\% & 3\% & 3\% & $0.757$ $[0.756, 0.758]$ \\
Raoult's law & $1.76$ & $2.09$ & $2.35$ & $2.74$ & 1\% & 1\% & 1\% & 1\% & no azeotrope \\
NN ensemble & $9.05$ & $2.31$ & $1.87$ & $13.55$ & 0\% & 0\% & 1\% & 0\% & $0.749$ $[0.678, 0.894]$ \\
\hline
\end{tabular}
\end{table}
\subsection{Computing Times and Consistency of Uncertainty Estimates} \label{sec:res_summary}

Table \ref{tab:times} collects the computational performance of TR-SAA for all the VI problems solved in this work. \emph{TR-SAA met the stationarity tolerance in all three stages of every problem.} The mechanistic and reference models (4 to 8 variables) were solved in $1.1$ to $46.1$ s and in 42 to 58 iterations, the PCML CSTR and VLE problems (29 to 70 variables) in $11.7$ to $213$ s, and the PCML membrane problem (55 variables) in $763$ s. Embedding an NN closure thus increases the computing time by factors of about 6 (CSTR), 12 (VLE), and 95 (membrane) relative to the reference models with the true constitutive relations. For the CSTR, the increase is caused by the larger number of iterations (200 versus 42); for the membrane process, both the number of iterations (367 versus 48) and the cost per iteration ($2.1$ versus $0.17$ s) increase, which reflects the 49 NN parameters, the 372 data residuals per sample, and the tight integration tolerances. First-order Adam on the same sample banks required $1{,}257$ s for the MKM, one of the smallest problems in Table \ref{tab:times}, and it terminated at its iteration budget.

\begin{table}[htbp]
\centering
\caption{Computational performance of TR-SAA for all VI problems solved in this work (nested banks with $K = 8 \rightarrow 32 \rightarrow 128$ samples). All problems met the stationarity tolerance in all three stages. Computing times exclude monitoring and the initial compilation of derivatives; they are not directly comparable across case studies, because the models use different solvers and tolerances.}
\label{tab:times}
\small
\setlength{\tabcolsep}{6pt}
\renewcommand{\arraystretch}{1.25}
\begin{tabular}{l l c c c}
\hline
\textbf{Case study} & \textbf{Model} & \textbf{Variables} & \textbf{Iterations} & \textbf{Time (s)} \\
\hline
MKM & Mechanistic & 8 & 55 & 46.1 \\
\hline
CSTR & Reference (true kinetics) & 4 & 42 & 2.0 \\
 & Mechanistic (Arrhenius) & 8 & 57 & 3.2 \\
 & PCML (VI on $\boldsymbol{\theta}_P$) & 29 & 200 & 11.7 \\
 & PCML (VI on $\boldsymbol{\theta}_P$ and NN) & 54 & 266 & 32.0 \\
\hline
Membrane & Reference (true fouling law) & 6 & 48 & 8.0 \\
 & Mechanistic (constant $\alpha$) & 8 & 58 & 7.5 \\
 & PCML (VI on $\boldsymbol{\theta}_P$) & 55 & 367 & 762.9 \\
\hline
VLE & Reference (true NRTL) & 4 & 49 & 3.9 \\
 & Mechanistic (Raoult) & 4 & 49 & 1.1 \\
 & Mechanistic (Margules) & 6 & 45 & 1.6 \\
 & PCML (VI on $\boldsymbol{\theta}_P$) & 37 & 191 & 46.3 \\
 & PCML (VI on $\boldsymbol{\theta}_P$ and NN) & 70 & 282 & 213.0 \\
\hline
\end{tabular}
\end{table}

We assess the consistency of the uncertainty estimates from three angles. \emph{Across optimizers}: for the MKM, the three optimizers minimize the same objective from the same initialization, so that any difference in their posteriors is an artifact of the optimizer. Adam-SAA reports posterior standard deviations of $k_1$ and $k_2$ that are $1.8$ and $2.0$ times larger than those of TR-SAA, and Adam-SGD reports posterior means that are shifted by up to $1.6$ posterior standard deviations and a standard deviation of $k_4$ that is $24\%$ smaller (Table \ref{tab:posterior}). When a first-order method stops at an iteration budget, \emph{the reported uncertainty thus depends on the optimizer and on its budget, not only on the model and data}.

\emph{Across model formulations}: embedding an NN closure should not distort the uncertainty of the physical parameters relative to a model with the true constitutive relation. Indeed, the posterior medians of the seven physical parameters of the three PCML models differ from those of the reference models by at most $0.6\%$, and the widths of their posteriors are between $1.0$ and $1.2$ times those of the reference models (Tables \ref{tab:cstr_post}, \ref{tab:mem_post}, and \ref{tab:vle_post}). The uncertainty of the physical parameters is also insensitive to how the NN parameters are treated (for the CSTR, CVs of $0.87\%$ and $0.37\%$ with point-estimated NN parameters and of $0.85\%$ and $0.33\%$ with VI over the NN parameters). The mechanistic models with incorrect closures are the exception: their posteriors are as narrow as those of the PCML models but exclude the true values, and their inconsistency is exposed by audit objectives that are $1.9$ and $3.3$ times larger (membrane and CSTR) and $40$ and $550$ times larger (Margules and Raoult) than those of the PCML models. \emph{Consistency with the reference model does not imply calibration, however}: for the VLE, the mean-field posteriors of the reference model itself are too narrow (Section \ref{sec:res_vle}).

\emph{Across sample banks}: the objective attained on the final training bank ($K = 128$) should agree with that attained on the independent audit bank. For the six CSTR and membrane problems with VI over the physical parameters, the two values differ by less than $0.5\%$ (e.g., $219.76$ versus $219.88 \pm 0.07$ for the PCML membrane model), which indicates that the solution is not fitted to the samples of the final bank. For the CSTR variant with VI over the NN parameters, the difference is larger ($142.07$ versus $146.14 \pm 0.48$, i.e., $2.8\%$), and the same holds for the VLE variant ($2.2\%$); \emph{larger banks are thus needed when the uncertainty of the ML component is quantified}.

\section{Conclusions and Future Work} \label{sec:conclusions}

We presented a VI framework for simultaneous parameter estimation and UQ of PCML models. These models complicate estimation and UQ because they have complex algebraic structures that embed NNs and physics. VI overcomes some of these challenges, and it is unique in that \emph{it simultaneously conducts estimation and determines the parameter samples that are used to conduct UQ}. The framework enforces the physics exactly in the forward pass of every Monte Carlo sample, so that the resulting predictive distributions are physically consistent. Because first-order VI methods can be slow to converge, we presented a second-order method based on a sequential SAA with nested sample banks and warm starts, solved with a trust-region method with Gauss-Newton curvature (TR-SAA).

For the microkinetic modeling of CO oxidation, VI-PCML recovered posterior densities of the kinetic parameters that contain the true values and that reveal which parameters are estimated reliably. Compared with an ensemble of unconstrained NODEs trained on four times more data, its predictions were about five times more accurate and satisfied the site balance. TR-SAA converged in 55 iterations and 46.1 s, whereas first-order Adam on the same sample banks reached a worse objective after $3{,}000$ iterations and 1,257.3 s. For a CSTR with unknown kinetics and a membrane process with unknown fouling, PCML models with embedded NN closures recovered the physical parameters with posteriors that closely follow those obtained with the true constitutive relations, whereas mechanistic models with incorrect closures yielded estimates biased by up to 13\% with posteriors that excluded the true values. The PCML models also predicted held-out experiments more accurately than the mechanistic models and than unconstrained NODE ensembles. For the VLE of a mixture that forms an azeotrope, where the standard physics (Raoult's law and the Margules model) are wrong or partially wrong, the PCML model reduced the prediction errors by one order of magnitude relative to the mechanistic models, whose intervals for the azeotrope composition were narrow and excluded the true values. With point-estimated NN parameters, however, the predictive bands reflect only the uncertainty of the physical parameters and are too narrow away from the data. VI over the NN parameters restored the coverage of the temperature bands in the VLE model ($78$ to $97\%$), but the intervals of the azeotrope composition narrowly missed the true values. Across six noise realizations, the $90\%$ intervals of the azeotropic composition contained the true value in only 10 of 24 cases, and the mean-field posteriors were too narrow even for the reference model with the true activity coefficients, because they neglect the correlation of the Antoine constants. \emph{Quantifying the uncertainty of the ML component reliably, and capturing parameter correlations, therefore remain open.}

Across all problems (4 to 70 variables), TR-SAA met the stationarity tolerance in every stage, with computing times between $1.1$ s and $13$ min. The uncertainty estimates were consistent across model formulations and sample banks, whereas first-order methods that stopped at an iteration budget gave posterior standard deviations that differed by up to a factor of two. Our results show that \emph{uncertainty estimates can be obtained together with the parameter estimates at a modest computational cost}, and we hope this encourages PCML developers to make UQ a routine part of model development.

Future work will (i) quantify the uncertainty of the ML components and capture parameter correlations with richer variational families (e.g., structured covariances and normalizing flows); (ii) assess the mean-field approximation against MCMC references, compare the trust-region method with quasi-Newton methods (e.g., L-BFGS), and use experimental data; (iii) scale the second-order approach to models with many parameters through Hessian-free Gauss-Newton products and parallel evaluation of samples; and (iv) use the variational posterior for closed-loop experimental design.

\section{Acknowledgments} \label{sec:acknowledgement}

We acknowledge funding support from the National Science Foundation under grant CBET-2315963.

\section*{Declaration of Generative AI Use}

During the preparation of this work, the authors used Claude Opus 5.5 (Anthropic) to improve the conciseness and organization of the text, to check the consistency of the document, and to clean up the code associated with this article. After using this tool, the authors reviewed and edited the content as needed and take full responsibility for the content of the publication.

\bibliography{ref}

\end{document}